\documentclass[letterpaper]{article} 
\usepackage[preprint]{aaai2027}  
\usepackage[hyphens]{url}  
\usepackage{graphicx} 
\usepackage{natbib}  
\usepackage{caption} 
\usepackage{algorithm}
\usepackage{algorithmic}
\usepackage{amsmath}
\usepackage{amssymb}
\usepackage{multirow}
\usepackage{array}

\usepackage{newfloat}
\usepackage{listings}
\DeclareCaptionStyle{ruled}{labelfont=normalfont,labelsep=colon,strut=off} 
\floatstyle{ruled}
\newfloat{listing}{tb}{lst}{}
\floatname{listing}{Listing}

\usepackage{booktabs}
\usepackage[table]{xcolor}

\title{VISTA: Variance-Stabilized Test-Time Adaptation for Real-World Raw Image Denoising}
\author{
    Mila Xu\textsuperscript{\rm 1,2,3},
    Xiaotong Luo\textsuperscript{\rm 4},
    Yuan Gao\textsuperscript{\rm 1,2}\corresponding,
    Xin Jin\textsuperscript{\rm 1,2},
    Wenjun Zeng\textsuperscript{\rm 1,2}
}
\affiliations{
    \textsuperscript{\rm 1}Ningbo Key Laboratory of Spatial Intelligence and Digital Derivative, Ningbo Institute of Digital Twin,\\ 
    Eastern Institute of Technology, Ningbo, Zhejiang 315200, P.R. China\\
    \textsuperscript{\rm 2}Zhejiang Key Laboratory of Industrial Intelligence and Digital Twin,
    Ningbo, Zhejiang 315200, P.R. China\\
    \textsuperscript{\rm 3}Ningbo University\\
    \textsuperscript{\rm 4}The Hong Kong Polytechnic University\\
    ygao@idt.eitech.edu.cn
}

\begin{document}

\maketitle

\begin{abstract}
Real-world raw image denoising is challenging due to camera-dependent and spatially varying sensor noise. Since collecting paired noisy-clean raw images is costly, self-supervised approaches have emerged as promising solutions. Existing self-supervised raw denoising methods rely on fixed noise parameters or offline calibration, limiting their generalization to unseen imaging conditions. We propose a calibration-free test-time adaptation framework named VISTA for raw denoising, which adapts noise distributions during denoising without updating the denoiser. VISTA integrates a Dual-Green PG Estimation strategy for noise parameter estimation, a VST-based Test-Time Adaptation module for image-specific noise refinement, and an Adaptive Global-Local Parameter Fusion mechanism for spatially varying noise. Experiments on the real-world raw benchmarks SIDD and DND demonstrate that VISTA achieves higher average PSNR than existing methods without additional training data. Moreover, compared with existing TTA approaches, VISTA enables more efficient adaptation by optimizing only noise parameters during inference. The source code and pre-trained models are available at \url{https://github.com/milax765/VISTA}.

\end{abstract}


\section{Introduction}

Raw image denoising aims to recover clean signals from noisy sensor measurements while preserving the original image information. To achieve accurate restoration, most existing approaches \cite{nafnet,restormer,sid} rely on noisy-clean paired data, of which the acquisition requires specialized equipment and controlled environments.
\begin{figure}[t]
\centering
\includegraphics[width=\columnwidth]{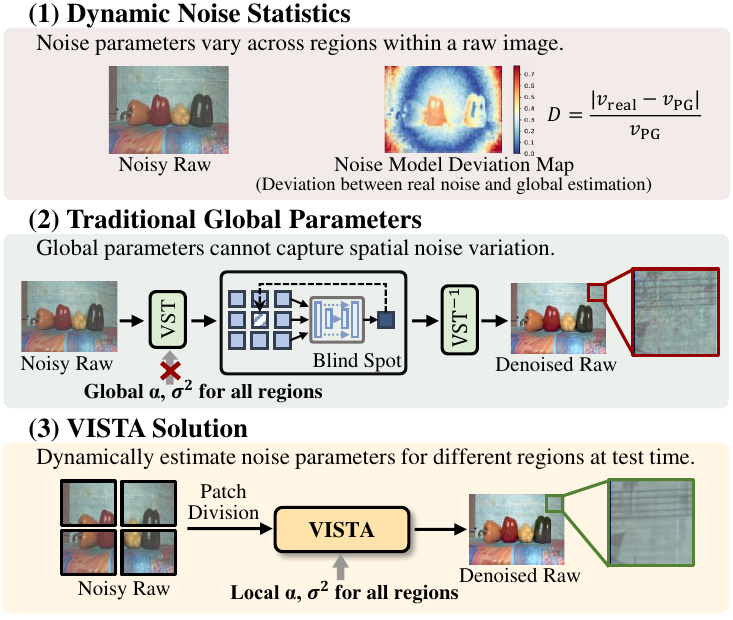} 
\caption{Motivation of VISTA. The deviation map reveals spatial noise variations beyond global PG modeling. (2) Global noise parameters fail to capture local characteristics, motivating (3) VISTA to adaptively estimate region-specific noise parameters at test time.}
\label{fig:vista-motivation}
\end{figure}

Recently, self-supervised methods based on blind spots \cite{n2s, n2v} have reduced the dependency on clean references, but rely on the assumption of noise consistency between training and testing. In real-world raw images, noise varies with sensor properties, exposure conditions, and spatial locations \cite{pg, pnnp}. As illustrated in Fig.~\ref{fig:vista-motivation}, the noise distribution within a raw image can vary significantly across different regions, with the deviation map revealing spatial noise variations that cannot be explained by global PG modeling alone. Therefore, fixed global noise models are insufficient to capture local characteristics. To satisfy the noise consistency assumption, variance stabilization transformation (VST) \cite{vst} is adopted to normalize raw noise, requiring accurate noise parameter estimation. However, fixed camera-specific noise parameters cannot adapt to spatially varying noise distributions \cite{physics}, resulting in limited generalization to unseen conditions. Therefore, enabling models to adapt to the test image itself without additional training data is essential for robust raw denoising.

In this work, we propose a calibration-free test-time adaptation framework for raw denoising. Instead of relying on fixed noise profiles or target-domain retraining \cite{pap, nafnet}, our method performs image-specific adaptation directly from noisy raw images. We leverage dual-green-channel differences for robust Poisson-Gaussian (PG) noise estimation and introduce a lightweight VST-based adaptation scheme with adaptive global-local noise modeling, without updating the denoising network.

The contributions of this paper are summarized as follows:
\begin{itemize}
    \item We propose VISTA, a calibration-free test-time adaptation framework for raw denoising that enables pre-trained models to adapt to unseen cameras and imaging conditions without clean references or additional training.

    \item We develop a PG noise estimation method based on dual-green-channel differences to suppress scene-dependent interference, followed by a test-time adaptation module for camera-specific noise refinement.
    
    \item We introduce an adaptive noise modeling mechanism that automatically selects global or local estimation according to spatial noise variation, improving robustness under diverse sensor conditions.
\end{itemize}

\section{Related Work}
\subsection{Raw Image Denoising}
Raw image denoising is a fundamental problem in low-level vision. Traditional methods, such as NLM \cite{nlm} and BM3D \cite{bm3d}, rely on image priors but mainly assume AWGN, which cannot model signal-dependent raw noise. Recent deep learning methods, including DnCNN \cite{dncnn}, Restormer \cite{restormer}, and NAFNet \cite{nafnet}, achieve impressive performance but require large-scale noisy-clean pairs and suffer from limited cross-sensor generalization. Physics-based noise models have also been explored to synthesize realistic training data for extreme low-light imaging \cite{physics_lowlight, physics}, but their performance relies on accurate noise characterization.

\subsection{Noise Modeling and Noise Parameter Estimation}
Raw sensor noise is commonly modeled by the Poisson-Gaussian (PG) model. Existing parameter estimation methods rely on camera calibration, multi-frame observations \cite{physics_noise}, single-image statistics \cite{pg}, or learning-based approaches such as NoiseFlow \cite{noiseflow}. Recent methods reduce calibration efforts by simplifying noise profiling \cite{noise_one_hour} or learning physics-informed noise distributions from dark frames \cite{pnnp}. However, they still require additional data or pre-trained models, limiting generalization to unseen sensors and conditions.

\subsection{Test-Time Adaptation for Image Denoising}

Test-time adaptation (TTA) aims to improve the robustness of pre-trained models by adapting them to target data during inference without additional annotations \cite{tent,cotta}. Deep Image Prior \cite{dip} demonstrates the effectiveness of optimizing image-specific priors at test time for restoration without external training data. Recent studies have explored TTA for image restoration, including self-supervised denoising adaptation \cite{ss-tta} and efficient adaptation strategies for super-resolution under unknown degradations \cite{efficient-tta}. Noise2VST \cite{noise2vst} performs test-time learning of image-specific VSTs for real-world denoising with unknown noise, but does not explicitly model spatially varying noise characteristics. However, existing methods mainly adapt models or intermediate representations, while directly optimizing raw noise parameters for denoising remains largely unexplored.

\subsection{Variance Stabilizing Transform}
Variance Stabilizing Transform (VST) \cite{vst} converts signal-dependent PG noise into approximately homoscedastic Gaussian noise. The Generalized Anscombe Transform (GAT) \cite{gat} extends the original Anscombe transform to PG noise and has been widely adopted in raw image denoising. Noise2VST \cite{noise2vst} integrates VST into self-supervised denoising but lacks smoothness constraints. Overall, the effectiveness of VST heavily depends on accurate noise parameter estimation, making robust PG parameter estimation crucial for subsequent denoising.

\section{Methods}
\subsection{Overview of the Proposed Framework}
\begin{figure*}[!t]
\centering
\includegraphics[width=0.75\textwidth]{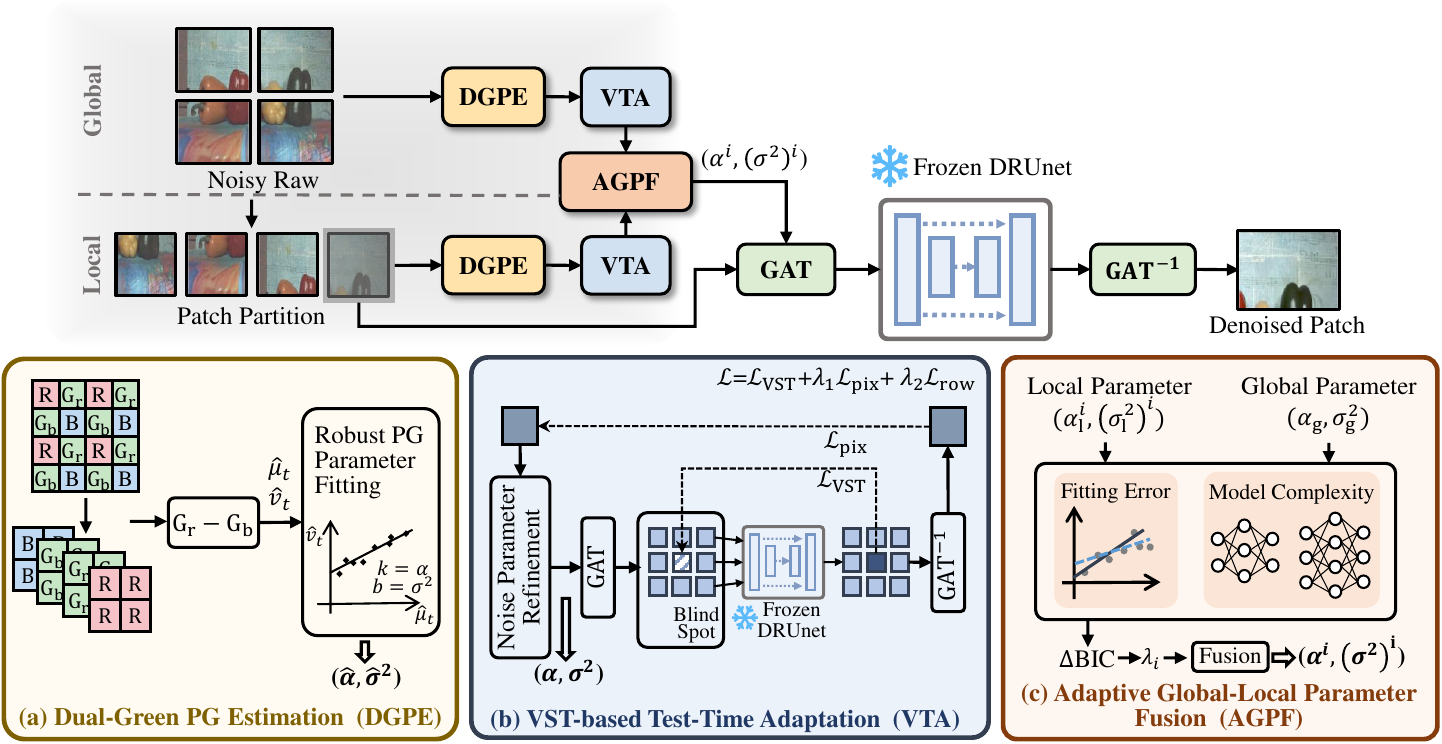} 
\caption{Overview of VISTA, a calibration-free TTA framework for raw denoising. VISTA estimates PG noise parameters via the DGPE module, refines them through VTA with a frozen denoiser, and adaptively fuses noise parameters through AGPF for robust denoising under diverse sensor noise conditions.}
\label{fig:vista-framework}
\end{figure*}

In this section, we present the proposed VISTA framework for raw image denoising. As shown in Fig.~\ref{fig:vista-framework}, we first introduce the Dual-Green PG Estimation (DGPE) strategy for noise parameter estimation. Then, we describe the VST-based Test-Time Adaptation (VTA) module, followed by the Adaptive Global-Local Parameter Fusion (AGPF) mechanism.

\subsection{Dual-Green PG Estimation\,(DGPE)}

\subsubsection{Dual-green noise statistics extraction}
Raw sensor noise is commonly modeled as a PG distribution:
\begin{equation}
y\sim \alpha \mathcal{P}\left(\frac{x}{\alpha}\right)+\mathcal{N}(0,\sigma^2),
\end{equation}
where $x$ denotes the clean signal and $y$ denotes the noisy signal. The corresponding noise variance is:
\begin{equation}
\mathrm{Var}(n)=\alpha x+\sigma^2,
\end{equation}
where $n$ denotes the sensor noise, $\alpha$ represents the shot noise intensity and $\sigma^2$ denotes the read noise variance.

Accurate estimation of $(\alpha,\sigma^2)$ is essential for VST and noise-aware raw denoising. However, existing methods typically require clean images, multiple observations, or pre-collected camera-specific noise profiles \cite{pap, sidd, noise_one_hour}. To enable calibration-free noise estimation, we estimate PG parameters directly from a single noisy raw image by exploiting the intrinsic redundancy of the Bayer pattern.

The Bayer pattern contains two green sampling positions in each $2\times2$ unit, denoted as $\mathbf{G}_r$ and $\mathbf{G}_b$, which are located in the red and blue rows, respectively. As illustrated in Fig.~\ref{fig:vista-framework}(a), DGPE exploits the redundancy between the two green channels to extract noise statistics from a single noisy raw image. The two green channels provide highly correlated observations of the underlying scene due to their similar spectral responses and spatial proximity. Although they are not sampled at exactly the same spatial locations, their difference becomes dominated by sensor noise in locally homogeneous regions. For locally homogeneous regions, the residual signal discrepancy is assumed to be negligible:
\begin{equation}
\mathbf{G}_r=\mathbf{x}+\mathbf{n}_r,\quad 
\mathbf{G}_b=\mathbf{x}+\mathbf{n}_b,
\end{equation}
where $\mathbf{x}$ denotes the clean signal matrix corresponding to green-channel sampling positions, and $\mathbf{n}_r$ and $\mathbf{n}_b$ represent the noise components in the two green-channel matrices.

By subtracting the two green sampling matrices, the common scene component is largely suppressed:
\begin{equation}
\mathbf{G}_r-\mathbf{G}_b
\approx
\mathbf{n}_r-\mathbf{n}_b .
\end{equation}

Assuming independent noise between the two green channels, the variance of the difference between the two green channels is:
\begin{equation}
\mathrm{Var}(\mathbf{G}_r-\mathbf{G}_b)
=
2(\alpha\mathbf{x}+\sigma^2).
\end{equation}
The expectation of the averaged green channels satisfies:
\begin{equation}
\mathrm{E}
\left[
\frac{\mathbf{G}_r+\mathbf{G}_b}{2}
\right]
=
\mathbf{x}.
\end{equation}

Therefore, the noise variance can be estimated from the variance of the green-channel difference, while the corresponding signal intensity can be approximated by the averaged green channels.

To estimate the PG noise parameters, we construct statistical samples by exploiting the spatial redundancy of the raw image. The raw image is divided into $T$ local tiles, where each tile is regarded as an independent statistical sample for PG parameter fitting. For the $t$-th tile, the green-channel matrices are denoted as $\mathbf{G}_{r}^{(t)}$ and $\mathbf{G}_{b}^{(t)}$. The local signal intensity and observed noise variance are calculated as:
\begin{equation}
\left\{
\begin{aligned}
\hat{\mu}_t &=
\mathrm{mean}
\left(
\frac{\mathbf{G}_{r}^{(t)}
+\mathbf{G}_{b}^{(t)}}{2}
\right),\\
\hat{v}_t &=
\frac{1}{2} \mathrm{mean} \left[
\mathrm{Var}
\left(
\mathbf{G}_{r}^{(t)}
-
\mathbf{G}_{b}^{(t)}
\right) \right].
\end{aligned}
\right.
\end{equation}
where $\hat \mu_t$ represents the average signal intensity of the $t$-th tile, and $\hat v_t$ denotes the corresponding observed noise variance. Each tile provides one statistical sample point $(\hat \mu_t,\hat v_t)$, and the measurement set for PG parameter estimation is:
\begin{equation}
\mathcal{S}
=
\{(\hat \mu_t,\hat v_t)\}_{t=1}^{T}.
\end{equation}

\subsubsection{Robust PG Parameter Fitting}
Although the dual-green difference provides a noise-sensitive statistic, scene variations may arise from spatial misalignment between the two green samples. Inspired by the robust low-texture statistical estimation in RPG-VST \cite{rpg}, we further adopt low-texture tile selection, Huber regression, Winsorized variance estimation, and Theil–Sen regression to mitigate scene and texture interference.

To alleviate variance imbalance, we optimize PG parameters in the log-variance domain. For the $t$-th tile, $\mathbf{x}_t$ denotes the illumination-corrected pixel intensities, and $\mu_t$ denotes the local signal intensity:
\begin{equation}
\mu_t=\frac{1}{|\mathbf{x}_t|}
\sum_{i\in \mathbf{x}_t}x_i .
\end{equation}

The observed noise variance $\hat{v}_t$ is estimated from the tile statistics, while the variance predicted by the current PG parameters is defined as:
\begin{equation}
v_t=\alpha \mu_t+\sigma^2,
\end{equation}
where $\alpha$ and $\sigma^2$ denote the shot- and read-noise parameters, respectively. The log-variance residual is defined as:
\begin{equation}
\ell_t
=
\log(\hat{v}_t+\varepsilon)
-
\log(v_t+\varepsilon).
\end{equation}

Since different tiles have different statistical reliability, we introduce a flatness-aware weight to reduce the influence of textured regions. Specifically, the coefficient of variation within the $t$-th tile is defined as:
\begin{equation}
f_t=
\frac{\mathrm{std}(\mathbf{x}_t)}
{\mathrm{mean}(\mathbf{x}_t)+\epsilon},
\end{equation}
where a larger $f_t$ indicates stronger local intensity variation and less reliable noise statistics. The corresponding weight is normalized as:
\begin{equation}
w_t=
\frac{f_t^{-1}}
{\max\limits_{j\in\{1,\dots,T\}} f_j^{-1}},
\end{equation}
The final PG parameters are optimized by minimizing the weighted log-variance residual:
\begin{equation}
(\hat{\alpha},\hat{\sigma}^2)
=
\arg\min_{\alpha,\sigma^2}
\sum_{t=1}^{T}w_t\ell_t^2 .
\end{equation}

The estimated parameters $(\hat{\alpha},\hat{\sigma}^2)$ are used for VST-based raw denoising. 

\subsection{VST-based Test-Time Adaptation\,(VTA)}

After obtaining the PG noise parameters, we apply VST to transform raw noise into a Gaussian domain. However, directly applying the estimated parameters is insufficient due to the residual mismatch between the statistical noise model and the actual denoising process. First, VST only approximates variance stabilization, and the transformed noise may deviate from the Gaussian distribution. Second, most Gaussian denoisers are designed for 3-channel sRGB images rather than 4-channel Bayer inputs. Channel conversion introduces a representation mismatch between PG-modeled noise statistics and those perceived by the denoiser.

\subsubsection{Image-Specific Noise Refinement}

To compensate for this mismatch, we introduce an image-specific test-time noise adaptation strategy. Instead of modifying the PG model, we refine the estimated noise parameters through lightweight scaling. Since the proposed noise estimation captures the relative relationship between shot noise and read noise, the remaining discrepancy can be modeled by two image-specific scale parameters:
\begin{equation}
\alpha=\hat{\alpha}\exp(\theta^{\alpha}),\quad
\sigma^2=\hat{\sigma}^2\exp(\theta^{\sigma}),
\end{equation}
where $\theta^{\alpha}$ and $\theta^{\sigma}$ are learnable refinement parameters. During adaptation, only these two parameters are optimized for each noisy raw image, while the denoising network remains fixed.

This parameter-only adaptation provides a lightweight calibration-free mechanism that adapts to unseen noise distributions without paired clean images or pre-collected calibration data. The optimization procedure is described below and summarized in Fig. \ref{fig:vista-framework}(b).

\subsubsection{VST Domain Adaptation}

The refined PG parameters are used for the generalized Anscombe transformation (GAT) \cite{gat}:
\begin{equation}
    z=f_{\mathrm{GAT}}(y;\alpha,\sigma^2)
    =
    2\sqrt{\frac{y}{\alpha}
    +\frac38
    +\frac{\sigma^2}{\alpha^2}}.
\end{equation}

After GAT, the transformed observation can be approximated as:
\begin{equation}
    z=f(x)+\varepsilon,\quad
    \varepsilon\sim\mathcal{N}(0,1),
\end{equation}
which enables blind-spot self-supervised denoising under the zero-mean noise assumption.

Since no clean reference is available, we employ blind-spot masking \cite{n2v} to construct a self-supervised objective by hiding the center pixels and predicting them from surrounding context. The masked VST observation is then fed into the frozen Gaussian denoiser to generate the reconstructed pixels. The adaptation loss is defined by comparing the reconstructed and original VST observations:
\begin{equation}
    \mathcal{L}_{\mathrm{VST}}
    =
    \frac{1}{|\mathcal{M}|}
    \sum_{i\in\mathcal{M}}
    \|\hat z_i-z_i\|_2^2 ,
\end{equation}
where $\mathcal{M}$ denotes masked pixels.

To compensate for VST approximation errors, we further introduce a raw-domain reconstruction loss:
\begin{equation}
    \mathcal{L}_{\mathrm{pix}}
    =
    \frac{1}{|\mathcal{M}|}
    \sum_{i\in\mathcal{M}}
    \|\hat y_i-y_i\|_1 .
\end{equation}

A row-wise regularization term is additionally employed to suppress residual row noise:
\begin{equation}
    \mathcal{L}_{\mathrm{row}}
    =
    \left\|
    \mathrm{Mean}_{row}(\hat G_r)
    -
    \mathrm{Mean}_{row}(\hat G_b)
    \right\|_1 .
\end{equation}

The final adaptation objective is:
\begin{equation}
    \mathcal{L}
    =
    \mathcal{L}_{\mathrm{VST}}
    +\lambda_1\mathcal{L}_{\mathrm{pix}}
    +\lambda_2\mathcal{L}_{\mathrm{row}},
\end{equation}

\subsection{Adaptive Global-Local Parameter Fusion (AGPF)}

Most PG noise estimation methods assume spatially stationary noise and estimate a single parameter pair for the entire raw image. However, sensor non-uniformity, readout circuits, and thermal effects can introduce spatial noise variations \cite{pnnp}. A global noise model may thus fail to capture local characteristics, leading to inaccurate VST transformation and degraded denoising performance.

To balance global stability and adaptability, we propose an Adaptive Global-Local Parameter Fusion (AGPF) strategy based on Bayesian model averaging (BMA) \cite{bma}, as illustrated in Fig.~\ref{fig:vista-framework}(c). Instead of designing fusion weights, we formulate global and local noise estimation as two competing models and determine their contributions according to statistical evidence.

The global PG parameters $(\alpha_{g},\sigma_{g}^2)$ are estimated by applying DGPE and VTA to the entire raw image. For local estimation, the same procedure is performed within each local region, yielding local parameters $(\alpha_{l}^{i},(\sigma_{l}^2)^i)$ for each region.

Although local estimation can capture spatial noise variations, it introduces more parameters and may become unstable when the statistical samples are insufficient. In contrast, the global model provides more robust estimation with lower variance due to its larger sample size, but may fail to characterize spatially varying noise patterns. Therefore, the global and local models provide complementary advantages: the former improves estimation stability, while the latter enhances spatial adaptability. We formulate them as two competing models and employ the Bayesian information criterion (BIC) \cite{bic} to automatically balance fitting accuracy and model complexity:
\begin{equation}
\mathrm{BIC}(\mathcal{M}_j)
=
n\log\left(\frac{\mathrm{RSS}_j}{n}\right)
+
k_j\log n,
\quad j\in\{g,l\}.
\end{equation}
where $\mathcal{M}_j$ denotes a noise estimation model, with $j\in\{g,l\}$ representing the global and local models, respectively; $n$ represents the number of valid tile samples used for model evaluation; $\mathrm{RSS}_j$ denotes the residual sum of squares between the observed noise variance and the variance predicted by the PG model fitted under $\mathcal{M}_j$; and $k_j$ indicates the number of free parameters in $\mathcal{M}_j$. The first term measures the fitting error, while the second term penalizes model complexity. Therefore, a lower BIC value indicates a better trade-off between noise modeling accuracy and model complexity.

For the global model, a single PG parameter pair $(\alpha_{\mathrm{g}},\sigma_{\mathrm{g}}^2)$ is estimated for the entire image, resulting in $k_g=2$.

For the local model, different spatial regions are allowed to have independent PG parameters. Since the local model is applied to the entire image, multiple local parameter groups are required. Therefore, its overall complexity depends on the number of effective spatial parameter groups:
\begin{equation}
k_l
=
2
\left\lceil
\frac{H}{2R+1}
\right\rceil
\left\lceil
\frac{W}{2R+1}
\right\rceil ,
\end{equation}
where $W$ and $H$ denote the number of tiles along the horizontal and vertical directions, respectively, and $R$ represents the radius of the local fitting window. The factor $2$ corresponds to the two PG parameters $(\alpha,\sigma^2)$ estimated for each spatial unit. A larger $k_l$ reflects the increased flexibility of the local model as well as its higher risk of overfitting.

The relative preference between the local and global models is measured by the BIC difference:
\begin{equation}
\Delta\mathrm{BIC}
=
\mathrm{BIC}(\mathcal{M}_{l})
-
\mathrm{BIC}(\mathcal{M}_{g}).
\end{equation}
When $\Delta\mathrm{BIC}<0$, the improvement in fitting accuracy provided by the local model outweighs its additional complexity, indicating stronger evidence for local estimation. Conversely, a positive $\Delta\mathrm{BIC}$ suggests that the simpler global model provides a more reliable estimation. Based on the BIC approximation of Bayesian model evidence, the posterior probability of the local model is calculated as:
\begin{equation}
\lambda
=
P(\mathcal{M}_{l}|\mathcal{D})
=
\frac{1}
{1+\exp(\Delta\mathrm{BIC}/2)},
\end{equation}
where $\mathcal{D}$ denotes the observed tile statistics, and $\lambda$ represents the posterior contribution of the local model. A smaller $\Delta\mathrm{BIC}$ leads to a larger $\lambda$, allowing the fused parameters to rely more on local estimation. In contrast, when the global model is preferred, $\lambda$ approaches zero and the fusion automatically falls back to global parameters.

Finally, the fused PG parameters used for VST transformation are obtained through Bayesian model averaging:
\begin{equation}
\begin{aligned}
\alpha^i
&=
\lambda\alpha_{l}^i
+
(1-\lambda)\alpha_{g},\\
(\sigma^i)^2
&=
\lambda(\sigma_{l}^i)^2
+
(1-\lambda)\sigma_{g}^2 .
\end{aligned}
\end{equation}

\section{Experiments}

\subsection{Implementation Details}

\subsubsection{Evaluation datasets}
We evaluate our method on two widely used real-world raw denoising benchmarks, including the Smartphone Image Denoising Dataset (SIDD) \cite{sidd, sidd2} and the Darmstadt Noise Dataset (DND) \cite{dnd}.

SIDD contains 320 noisy-clean raw image pairs from five smartphone cameras under diverse illumination conditions. Following previous works, we use the official validation set and evaluate PSNR, SSIM, and LPIPS.

DND contains 50 high-resolution noisy raw images from four consumer cameras. Since ground truth is unavailable, we submit denoised results to the online benchmark server. It provides a more challenging setting to evaluate the generalization ability of our method.

\subsubsection{Compared methods}

We compare VISTA with representative raw denoising methods. BM3D \cite{bm3d} is a classical non-learning denoising method based on block matching and 3D filtering. SID \cite{sid} learns raw denoising from paired noisy-clean images collected under extreme low-light conditions. NAFNet \cite{nafnet} is adopted as a supervised raw denoising baseline. Retinex-RAWMamba \cite{mamba} integrates Retinex decomposition with Mamba to jointly perform denoising and demosaicing. YOND \cite{yond} combines coarse-to-fine noise estimation, expectation-matched VST, and SNR-guided denoising for camera-independent blind raw denoising. NoiseFlow \cite{noiseflow} models real-world raw noise distributions using normalizing flows. CFNE \cite{cfne} estimates noise parameters from raw images without camera calibration. PAP+HB \cite{pap} synthesizes realistic raw noise by considering camera-specific noise characteristics. DCDNet \cite{dcdnet} performs iterative self-supervised denoising by jointly optimizing a denoiser and a noise estimator. Neighbor2Neighbor \cite{neighbor2neighbor} generates self-supervised training pairs from neighboring pixels for denoising without clean images. Noise2VST \cite{noise2vst} leverages variance stabilization transformation for self-supervised raw denoising. 

\begin{table*}[htbp]
\centering
\small
\setlength{\tabcolsep}{2pt}
\renewcommand{\arraystretch}{1.3} 
\begin{tabular}{c l *{5}{ccc}}
\toprule
\multirow{2}{*}{\textbf{Category}} & \multirow{2}{*}{\textbf{Method}} & \multicolumn{3}{c}{\textbf{GP (n=44)}} & \multicolumn{3}{c}{\textbf{S6 (n=28)}} & \multicolumn{3}{c}{\textbf{IP (n=74)}} & \multicolumn{3}{c}{\textbf{G4 (n=20)}} & \multicolumn{3}{c}{\textbf{N6 (n=28)}} \\
\cmidrule(lr){3-5} \cmidrule(lr){6-8} \cmidrule(lr){9-11} \cmidrule(lr){12-14} \cmidrule(lr){15-17}
& & PSNR & SSIM & LPIPS & PSNR & SSIM & LPIPS & PSNR & SSIM & LPIPS & PSNR & SSIM & LPIPS & PSNR & SSIM & LPIPS \\
\midrule

Traditional & \begin{tabular}[c]{@{}l@{}}BM3D\end{tabular}
& 47.75 & 0.974 & \underline{0.014} 
& 45.34 & 0.968 & 0.024 
& 53.12 & 0.993 & \textbf{0.003} 
& 47.81 & 0.988 & \underline{0.009} 
& 44.51 & 0.964 & 0.024 \\
\cmidrule(lr){1-17}

\multirow{4}{*}{\shortstack[c]{Learning-\\[-2pt]Based}} 
& \begin{tabular}[c]{@{}l@{}}SID\end{tabular}
& 46.22 & 0.977 & 0.022 
& 47.49 & 0.979 & 0.020 
& 52.40 & 0.994 & 0.007
& 47.83 & 0.991 & 0.011 
& 45.06 & 0.979 & 0.024 \\

& \begin{tabular}[c]{@{}l@{}}NAFNet\end{tabular} 
& 47.04 & 0.980 & 0.017 
& 48.09 & 0.980 & \underline{0.016} 
& 53.06 & \underline{0.995} & 0.006
& 48.57 & 0.993 & \textbf{0.007} 
& 45.74 & 0.976 & \underline{0.017} \\

& \begin{tabular}[c]{@{}l@{}}Retinex-RAWMamba\end{tabular}
& 46.47 & 0.977 & 0.028 
& 46.37 & 0.973 & 0.036 
& 52.60 & 0.994 & 0.008
& 47.97 & 0.992 & 0.011 
& 44.94 & 0.969 & 0.041 \\

& \begin{tabular}[c]{@{}l@{}}YOND\end{tabular}
& 46.73 & 0.976 & 0.028 
& 46.35 & 0.971 & 0.036 
& 52.73 & 0.994 & 0.007
& 48.25 & 0.992 & 0.009 
& 44.92 & 0.965 & 0.036 \\

\cmidrule(lr){1-17}
\multirow{3}{*}{\shortstack[c]{Synthetic\\[-2pt]Data}} 
& \begin{tabular}[c]{@{}l@{}}NoiseFlow\end{tabular} 
& 43.16 & 0.933 & 0.112 
& 44.96 & 0.952 & 0.221 
& 48.99 & 0.986 & 0.062 
& 43.67 & 0.973 & 0.112 
& 40.23 & 0.904 & 0.241 \\

& \begin{tabular}[c]{@{}l@{}}PAP+HB\end{tabular}
& \underline{49.97} & \underline{0.993} & 0.037 
& 48.26 & 0.989 & 0.044 
& 55.41 & \textbf{0.996} & 0.014 
& -- & -- & -- 
& -- & -- & -- \\

& \begin{tabular}[c]{@{}l@{}}CFNE\end{tabular}
& 47.74 & \underline{0.993} & 0.056 
& \textbf{50.34} & \textbf{0.990} & 0.054 
& 54.57 & \textbf{0.996} & 0.018 
& 48.67 & 0.993 & 0.031 
& 46.34 & 0.975 & 0.076 \\
\cmidrule(lr){1-17}

\begin{tabular}[c]{@{}c@{}}Self-\\[-3pt]Supervised\end{tabular}
& DCDNet
& 49.55 & 0.986 & 0.044
& 49.02 & \textbf{0.990} & 0.046
& 54.28 & 0.994 & 0.014
& 48.28 & 0.989 & 0.021
& 46.09 & 0.972 & 0.042 \\
\cmidrule(lr){1-17}

\multirow{4}{*}{TTA} 
& \begin{tabular}[c]{@{}l@{}}Neighbor2Neighbor\end{tabular}
& 46.57 & 0.977 & 0.017
& 47.70 & 0.979 & \underline{0.016}
& 52.68 & 0.994 & \underline{0.004} 
& 47.96 & 0.991 & \textbf{0.007} 
& 45.35 & 0.973 & 0.020 \\

& \begin{tabular}[c]{@{}l@{}}Noise2VST\end{tabular}
& 46.16 & 0.989 & 0.076 
& 48.61 & \textbf{0.990} & 0.060 
& 54.11 & 0.992 & 0.077 
& 48.42 & \underline{0.994} & 0.050 
& 46.44 & \textbf{0.989} & 0.076 \\

& \cellcolor{gray!10}\begin{tabular}[c]{@{}l@{}}VISTA (Ours)\end{tabular}
& \cellcolor{gray!10}\textbf{50.15} & \cellcolor{gray!10}\textbf{0.995} & \cellcolor{gray!10}\textbf{0.012}
& \cellcolor{gray!10}\underline{49.04} & \cellcolor{gray!10}\underline{0.988} & \cellcolor{gray!10}\textbf{0.015}
& \cellcolor{gray!10}\textbf{56.44} & \cellcolor{gray!10}\textbf{0.996} & \cellcolor{gray!10}\textbf{0.003}
& \cellcolor{gray!10}\textbf{50.53} & \cellcolor{gray!10}\textbf{0.995} & \cellcolor{gray!10}\textbf{0.007}
& \cellcolor{gray!10}\textbf{47.93} & \cellcolor{gray!10}\underline{0.984} & \cellcolor{gray!10}\textbf{0.014} \\

& \cellcolor{gray!10}\begin{tabular}[c]{@{}l@{}}VISTA-Lite (Ours)\end{tabular}
& \cellcolor{gray!10}49.58 & \cellcolor{gray!10}0.990 & \cellcolor{gray!10}0.015
& \cellcolor{gray!10}48.76 & \cellcolor{gray!10}0.986 & \cellcolor{gray!10}0.018
& \cellcolor{gray!10}\underline{55.98} & \cellcolor{gray!10}\textbf{0.996} & \cellcolor{gray!10}\underline{0.004}
& \cellcolor{gray!10}\underline{50.24} & \cellcolor{gray!10}\underline{0.994} & \cellcolor{gray!10}0.010
& \cellcolor{gray!10}\underline{47.47} & \cellcolor{gray!10}0.982 & \cellcolor{gray!10}0.018 \\

\bottomrule
\end{tabular}
\caption{Denoising results on the SIDD dataset. All metrics are evaluated in the raw image domain. The best and second-best results are highlighted in \textbf{bold} and \underline{underline}, respectively. The methods are categorized into traditional methods, supervised learning-based methods, synthetic-noise-based methods, self-supervised methods, and TTA methods. Since PAP+HB only provides noise parameters for three cameras in SIDD, its results are reported only for these cameras.}
\label{tab:SIDD}
\end{table*}

\subsubsection{Experimental Settings}
For each test image, the 4-channel Bayer raw input is converted into two 3-channel views, $[\mathrm{R},\mathrm{G_r},\mathrm{B}]$ and $[\mathrm{R},\mathrm{G_b},\mathrm{B}]$, following Noise2VST~\cite{n2v}. We evaluate two variants: VISTA uses DRUNet~\cite{drunet}, while VISTA-Lite adopts lightweight FFDNet~\cite{ffdnet}. Both denoisers directly use the pretrained Gaussian denoising weights released with their respective official implementations and remain frozen during TTA.

During adaptation, only two parameters are optimized for each patch, while the denoising network remains fixed. We employ an alternating optimization strategy to mitigate potential interference between updates of the two coupled noise parameters. No clean images or additional calibration data are used. The parameters are initialized to zero and optimized with Adam for 5 epochs using a learning rate of 0.01. The blind-spot mask ratio is set to 5\%. Adaptation is performed on $256\times256$ patches with 32-pixel overlap. All experiments are conducted on a single NVIDIA RTX 3090 GPU.

\subsection{Real Image Denoising}
We conduct experiments on the SIDD benchmark following CFNE's split, with scenes 1, 2, and 8 for training and the remaining scenes for testing. This split is also used for all supervised baselines due to the lack of reproducible CFNE code, while TTA methods adapt exclusively on test scenes. We evaluate two variants: VISTA with pretrained DRUNet and VISTA-Lite with lightweight FFDNet for faster inference. We compare them against representative methods, reporting CFNE and NoiseFlow results from their original papers and reproducing other baselines under the same protocol.

As shown in Table~\ref{tab:SIDD}, VISTA obtains the highest PSNR on four cameras without clean ground truth or camera-specific calibration. VISTA-Lite further maintains comparable denoising performance with a lightweight backbone.  Visualization results in the supplementary material further demonstrate the effectiveness of VISTA and VISTA-Lite in preserving fine details and suppressing RAW noise. The relatively lower performance on S6 is consistent with the limitations of the PG noise model. Noise2NoiseFlow \cite{noise2noiseflow} reported a KL divergence of 0.444 for the PG noise model on S6, substantially higher than those on other cameras. \textit{Estimating Fine-Grained Noise Model via Contrastive Learning} Zou et al. \cite{estimating} reported KL divergences of 0.1023 for PG and 0.0432 for CANGAN on S6, further highlighting the limitations of PG noise modeling.

\subsubsection{Adaptation Efficiency}
To evaluate TTA efficiency, we compare VISTA with Noise2VST \cite{noise2vst} and Neighbor2Neighbor \cite{neighbor2neighbor} under the same setting using $512\times512$ patches. Each method is adapted until convergence, and the average adaptation time per image is reported. As shown in Table~\ref{tab:tta_efficiency}, VISTA achieves competitive efficiency by optimizing only image-specific noise parameters, while VISTA-Lite further reduces the cost with a lightweight backbone.
\begin{table}[h]
\centering
\small
\setlength{\tabcolsep}{3pt} 
\renewcommand{\arraystretch}{1.1} 
\begin{tabular}{lcc}
\toprule
\multirow{2}{*}{Method} & TTA Time & \multirow{2}{*}{Speedup} \\
                        & (s/image)     &   \\
\midrule
Neighbor2Neighbor\cite{neighbor2neighbor} & 6.2 & 4.5$\times$ \\
Noise2VST\cite{noise2vst} & 28.0 & 1.0$\times$ \\
\rowcolor{gray!10} VISTA & 13.5 & 2.1$\times$ \\
\rowcolor{gray!10} VISTA-Lite & \textbf{2.6} & \textbf{10.8$\times$} \\
\bottomrule
\end{tabular}
\caption{Comparison of TTA efficiency.}
\label{tab:tta_efficiency}
\end{table}

\subsection{Effect of Noise Parameter Estimation}

To evaluate the impact of noise parameter estimation on VST-based raw denoising, we follow the same experimental settings as the real image denoising experiments and compare PG parameters from three sources: the parameters provided by SIDD \cite{sidd}, PAP+HB estimated parameters \cite{pap}, and our estimated parameters. PAP+HB provides noise parameters for only three cameras. The results are reported in Table~\ref{tab:params}. Our estimated parameters provide more accurate PG modeling and achieve better denoising performance.

The fitting analysis in the supplementary material further validates our noise parameter estimation scheme. We perform PG fitting using the estimated parameters from the three strategies and visualize the corresponding fitting curves and $R^2$. These results provide a direct demonstration that our proposed estimation method achieves better fitting accuracy.
\begin{table}[H]
\centering

\small
\setlength{\tabcolsep}{7pt}      
\renewcommand{\arraystretch}{1}  
\begin{tabular}{cccc}
\toprule  
Sources & PSNR & SSIM & LPIPS\\ 
\midrule  
SIDD \cite{sidd} & 49.90 & 0.979 & 0.031\\ 
PAP+HB \cite{pap} & 50.16 & 0.970 & 0.027\\ 
\rowcolor{gray!10} VISTA (Ours) & \textbf{53.13} & \textbf{0.994} & \textbf{0.008} \\ 
\bottomrule  
\end{tabular}
\caption{Comparison of Noise Parameters on 3 Cameras.}
\label{tab:params}
\end{table}

\subsection{Ablation Studies}
All ablation experiments use VISTA as the default framework and follow the same experimental settings as the real image denoising experiments.

We first investigate the impact of different raw noise estimation strategies. We compare three raw noise estimation strategies: (1) Single-G using one green channel, (2) RGGB using all Bayer channels, and (3) DGPE using the proposed dual-green difference. As shown in Table~\ref{tab:channel}, DGPE achieves the best performance. Single-G and RGGB estimations are affected by image structures and channel variations, while the dual-green difference suppresses image content and provides more reliable PG noise estimation. 
\begin{table}[H]
\centering

\small
\setlength{\tabcolsep}{15pt}       
\renewcommand{\arraystretch}{1}  
\begin{tabular}{cccc}
\toprule  
 & PSNR & SSIM & LPIPS \\ 
\midrule   
Single G   & 50.50 & 0.990 & 0.028 \\ 
4 channels & 50.77 & \textbf{0.991} & 0.035\\ 
\rowcolor{gray!10} DGPE (Ours)  & \textbf{52.11} & \textbf{0.991} & \textbf{0.009}\\
\bottomrule  
\end{tabular}
\caption{Ablation of the DGPE strategy.}
\label{tab:channel}
\end{table}

We then evaluate the contribution of the proposed VTA module. Without adaptation, the initial noise parameters estimated from raw statistics are directly used for VST transformation. In addition to PSNR, SSIM, and LPIPS, we report $R^2$ to evaluate noise parameter estimation accuracy. As shown in Table~\ref{tab:calibration}, removing VTA degrades performance, highlighting its role in noise parameter refinement and RAW denoising.
\begin{table}[H]
\centering

\small
\setlength{\tabcolsep}{10pt}    
\renewcommand{\arraystretch}{1} 
\begin{tabular}{ccccc}
\toprule  
 & PSNR & SSIM & LPIPS & $R^2$ \\ 
\midrule  
w/o VTA & 50.53 & 0.989 & 0.033 & 0.678\\ 
\rowcolor{gray!10} w. VTA (Ours)  & \textbf{52.11} & \textbf{0.991} & \textbf{0.009} & \textbf{0.704}\\ 
\bottomrule  
\end{tabular}
\caption{Ablation of the VTA module.}
\label{tab:calibration}
\end{table}

We evaluate AGPF on the S6 camera by comparing four settings: Global, Local, fixed $\lambda=0.5$, and Adaptive Fusion. As shown in Table~\ref{tab:fusion}, adaptive fusion achieves a better balance between global and local noise modeling. Results across all cameras are provided in the supplementary material.
\begin{table}[H]
\centering
\small

\setlength{\tabcolsep}{15pt}    
\renewcommand{\arraystretch}{1} 
\begin{tabular}{cccc}
\toprule 
 & PSNR & SSIM & LPISPS \\ 
\midrule 
Global ($\lambda=0$)   & 48.47 & 0.986 & 0.042 \\ 
Local ($\lambda=1$)   & 48.96 & 0.988 & 0.039  \\ 
$\lambda=0.5$   & 48.20 & 0.976 & 0.045  \\ 
\rowcolor{gray!10}Adaptive (Ours)& \textbf{49.04} & \textbf{0.988} & \textbf{0.015}\\ 
\bottomrule 
\end{tabular}
\caption{Ablation of the AGPF mechanism.}
\label{tab:fusion}
\end{table}

\subsection{Robustness Evaluation}
\begin{figure}[h]
\centering
\includegraphics[width=\columnwidth]{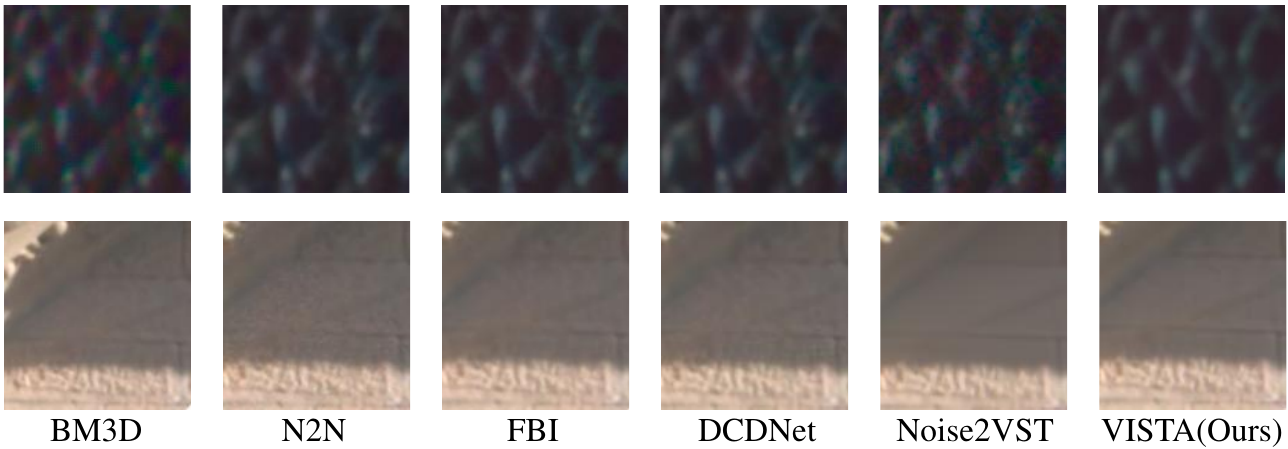} 
\caption{The denoising results for DND dataset.}
\label{fig3}
\end{figure}

To further evaluate the generalization ability of VISTA, we conduct additional experiments on the DND benchmark. Without any additional target-domain paired or calibration data, we directly apply our proposed framework to each test image and perform self-supervised test-time adaptation before evaluation. We compare VISTA with several representative RAW denoising methods under the same evaluation protocol. The quantitative results are summarized in Table~\ref{tab:dnd}, demonstrating that VISTA achieves competitive performance on DND. Visual results are presented in Fig. \ref{fig3}.
\begin{table}[H]
\centering

\small
\setlength{\tabcolsep}{2pt} 
\renewcommand{\arraystretch}{1.1}   
\begin{tabular}{lcccc}
\toprule  
\multirow{2}{*}{Methods} & \multicolumn{2}{c}{on RAW} & \multicolumn{2}{c}{on sRGB} \\ 
\cmidrule(lr){2-3} \cmidrule(lr){4-5} 
 & PSNR & SSIM & PSNR & SSIM \\ 
\midrule  
BM3D \cite{bm3d}   & 46.64   & 0.972          & 37.78   & 0.931 \\ 
N2N \cite{noise2noise}  & 48.13  & 0.979 & 39.01 & 0.947 \\ 
FBI \cite{fbi}  & 48.09 & 0.979   & 39.10 & 0.946 \\ 
DCDNet \cite{dcdnet} & 48.24  & \textbf{0.980} & 39.10 & 0.947 \\ 
Noise2VST \cite{noise2vst} & 47.94 & 0.978         & 39.01 & 0.944 \\ 
\rowcolor{gray!10} VISTA (Ours)   & \textbf{48.33}  & 0.979          & \textbf{39.52} & \textbf{0.948} \\ 
\bottomrule  
\end{tabular}
\caption{Denoising Results on DND Dataset.}
\label{tab:dnd}
\end{table}

\section{Conclusion}
In this paper, we propose VISTA, a calibration-free and efficient test-time adaptation framework for real-world raw image denoising. By combining DGPE, VTA, and AGPF, VISTA reduces the reliance on additional training data and adapts to image-specific noise characteristics without updating the pretrained denoiser. Extensive experiments on the SIDD and DND benchmarks demonstrate consistent improvements over existing approaches under diverse camera conditions,while maintaining low adaptation overhead. Moreover, the lightweight VISTA-Lite variant further improves efficiency,showing the potential for practical deployment on resource-constrained devices.These results validate the effectiveness of VISTA in adapting to diverse sensor noise characteristics without additional training or calibration procedures. However, VISTA still relies on the PG noise assumption and may experience performance degradation under severe non-Gaussian degradations or complex sensor artifacts. Future work will explore more flexible noise modeling strategies and efficient adaptation mechanisms for challenging scenarios, such as extreme low-light imaging and emerging camera sensors.

\section*{Acknowledgments}
This work was supported by the OmniVision-IDT Joint Laboratory for Intelligent Image Sensing under the project "Research on Frontier Technologies of Intelligent Image Sensing"; by Grants of NSFC 62672260, 62302246, ZJNSFC LQ23F010008, Ningbo 2023D-001-01 \&  2023Z237 \& 2024Z284 \& 2024Z289 \& 2023CX050011 \& 2025Z038 \& 2025Z028 \& 2025Z059; and by High Performance Computing Center at Ningbo Institute of Digital Twin and Eastern Institute of Technology, Ningbo.

\bibliography{aaai2027}

@inproceedings{sid,
  title={Learning to see in the dark},
  author={Chen, Chen and Chen, Qifeng and Xu, Jia and Koltun, Vladlen},
  booktitle={Proceedings of the IEEE conference on computer vision and pattern recognition},
  pages={3291--3300},
  year={2018}
}

@inproceedings{nafnet,
  title={Simple baselines for image restoration},
  author={Chen, Liangyu and Chu, Xiaojie and Zhang, Xiangyu and Sun, Jian},
  booktitle={European conference on computer vision},
  pages={17--33},
  year={2022},
  organization={Springer}
}

@inproceedings{restormer,
  title={Restormer: Efficient transformer for high-resolution image restoration},
  author={Zamir, Syed Waqas and Arora, Aditya and Khan, Salman and Hayat, Munawar and Khan, Fahad Shahbaz and Yang, Ming-Hsuan},
  booktitle={Proceedings of the IEEE/CVF conference on computer vision and pattern recognition},
  pages={5728--5739},
  year={2022}
}

@inproceedings{n2s,
  title={Noise2self: Blind denoising by self-supervision},
  author={Batson, Joshua and Royer, Loic},
  booktitle={International conference on machine learning},
  pages={524--533},
  year={2019},
  organization={PMLR}
}

@article{pg,
  title={Practical Poissonian-Gaussian noise modeling and fitting for single-image raw-data},
  author={Foi, Alessandro and Trimeche, Mejdi and Katkovnik, Vladimir and Egiazarian, Karen},
  journal={IEEE transactions on image processing},
  volume={17},
  number={10},
  pages={1737--1754},
  year={2008},
  publisher={IEEE}
}

@article{pnnp,
  title={Learning Physics-Informed Noise Models from Dark Frames for Low-Light Raw Image Denoising},
  author={Feng, Hansen and Wang, Lizhi and Huang, Yiqi and Wang, Yuzhi and Zhu, Lin and Huang, Hua},
  journal={IEEE Transactions on Pattern Analysis and Machine Intelligence},
  year={2026},
  publisher={IEEE}
}

@book{vst,
  title={Image processing and data analysis: the multiscale approach},
  author={Starck, Jean-Luc and others},
  year={1998},
  publisher={Cambridge University Press}
}

@inproceedings{physics,
  title={Physics-guided iso-dependent sensor noise modeling for extreme low-light photography},
  author={Cao, Yue and Liu, Ming and Liu, Shuai and Wang, Xiaotao and Lei, Lei and Zuo, Wangmeng},
  booktitle={Proceedings of the IEEE/CVF Conference on Computer Vision and Pattern Recognition},
  pages={5744--5753},
  year={2023}
}

@inproceedings{nlm,
  title={A non-local algorithm for image denoising},
  author={Buades, Antoni and Coll, Bartomeu and Morel, J-M},
  booktitle={2005 IEEE computer society conference on computer vision and pattern recognition (CVPR'05)},
  volume={2},
  pages={60--65},
  year={2005},
  organization={Ieee}
}

@article{bm3d,
  title={Image denoising by sparse 3-D transform-domain collaborative filtering},
  author={Dabov, Kostadin and Foi, Alessandro and Katkovnik, Vladimir and Egiazarian, Karen},
  journal={IEEE Transactions on image processing},
  volume={16},
  number={8},
  pages={2080--2095},
  year={2007},
  publisher={IEEE}
}

@article{dncnn,
  title={Beyond a gaussian denoiser: Residual learning of deep cnn for image denoising},
  author={Zhang, Kai and Zuo, Wangmeng and Chen, Yunjin and Meng, Deyu and Zhang, Lei},
  journal={IEEE transactions on image processing},
  volume={26},
  number={7},
  pages={3142--3155},
  year={2017},
  publisher={IEEE}
}

@inproceedings{physics_noise,
  title={A physics-based noise formation model for extreme low-light raw denoising},
  author={Wei, Kaixuan and Fu, Ying and Yang, Jiaolong and Huang, Hua},
  booktitle={Proceedings of the IEEE/CVF Conference on Computer Vision and Pattern Recognition},
  pages={2758--2767},
  year={2020}
}

@inproceedings{noiseflow,
  title={Noise flow: Noise modeling with conditional normalizing flows},
  author={Abdelhamed, Abdelrahman and others},
  booktitle={Proceedings of the IEEE/CVF international conference on computer vision},
  pages={3165--3173},
  year={2019}
}

@article{tent,
  title={Tent: Fully test-time adaptation by entropy minimization},
  author={Wang, Dequan and Shelhamer, Evan and Liu, Shaoteng and Olshausen, Bruno and Darrell, Trevor},
  journal={arXiv preprint arXiv:2006.10726},
  year={2020}
}

@inproceedings{cotta,
  title={Continual test-time domain adaptation},
  author={Wang, Qin and Fink, Olga and Van Gool, Luc and Dai, Dengxin},
  booktitle={Proceedings of the IEEE/CVF conference on computer vision and pattern recognition},
  pages={7201--7211},
  year={2022}
}

@inproceedings{dip,
  title={Deep image prior},
  author={Ulyanov, Dmitry and Vedaldi, Andrea and Lempitsky, Victor},
  booktitle={Proceedings of the IEEE conference on computer vision and pattern recognition},
  pages={9446--9454},
  year={2018}
}

@inproceedings{noise2vst,
  title={Self-calibrated variance-stabilizing transformations for real-world image denoising},
  author={Herbreteau, S{\'e}bastien and others},
  booktitle={Proceedings of the IEEE/CVF International Conference on Computer Vision},
  pages={10496--10506},
  year={2025}
}

@article{gat,
  title={Optimal inversion of the generalized Anscombe transformation for Poisson-Gaussian noise},
  author={Makitalo, Markku and Foi, Alessandro},
  journal={IEEE transactions on image processing},
  volume={22},
  number={1},
  pages={91--103},
  year={2012},
  publisher={IEEE}
}

@inproceedings{sidd,
  title={A high-quality denoising dataset for smartphone cameras},
  author={Abdelhamed, Abdelrahman and others},
  booktitle={Proceedings of the IEEE conference on computer vision and pattern recognition},
  pages={1692--1700},
  year={2018}
}

@inproceedings{dnd,
  title={Benchmarking denoising algorithms with real photographs},
  author={Plotz, Tobias and Roth, Stefan},
  booktitle={Proceedings of the IEEE conference on computer vision and pattern recognition},
  pages={1586--1595},
  year={2017}
}

@inproceedings{pap,
  title={Rethinking noise synthesis and modeling in raw denoising},
  author={Zhang, Yi and Qin, Hongwei and Wang, Xiaogang and Li, Hongsheng},
  booktitle={Proceedings of the IEEE/CVF International Conference on Computer Vision},
  pages={4593--4601},
  year={2021}
}

@article{cfne,
  title={Calibration-free raw image denoising via fine-grained noise estimation},
  author={Zou, Yunhao and Fu, Ying and Zhang, Yulun and Zhang, Tao and Yan, Chenggang and Timofte, Radu},
  journal={IEEE Transactions on Pattern Analysis and Machine Intelligence},
  year={2025},
  publisher={IEEE}
}

@inproceedings{dcdnet,
  title={Iterative denoiser and noise estimator for self-supervised image denoising},
  author={Zou, Yunhao and Yan, Chenggang and Fu, Ying},
  booktitle={Proceedings of the IEEE/CVF International Conference on Computer Vision},
  pages={13265--13274},
  year={2023}
}

@article{physics_lowlight,
  title={Physics-based noise modeling for extreme low-light photography},
  author={Wei, Kaixuan and Fu, Ying and Zheng, Yinqiang and Yang, Jiaolong},
  journal={IEEE Transactions on Pattern Analysis and Machine Intelligence},
  volume={44},
  number={11},
  pages={8520--8537},
  year={2021},
  publisher={IEEE}
}

@inproceedings{noise_one_hour,
  title={Noise modeling in one hour: Minimizing preparation efforts for self-supervised low-light raw image denoising},
  author={Li, Feiran and Jiang, Haiyang and Iso, Daisuke},
  booktitle={Proceedings of the Computer Vision and Pattern Recognition Conference},
  pages={5699--5708},
  year={2025}
}

@InProceedings{sidd2,
author = {Abdelhamed, Abdelrahman and Timofte, Radu and Brown, Michael S. and others},
title = {NTIRE 2019 Challenge on Real Image Denoising: Methods and Results},
booktitle = {The IEEE/CVF Conference on Computer Vision and Pattern Recognition Workshops (CVPRW)},
month = {June},
year = {2019}
}

@inproceedings{ss-tta,
  title={SS-TTA: Test-time adaption for self-supervised denoising methods},
  author={Fahim, Masud An-Nur Islam and Boutellier, Jani},
  booktitle={Proceedings of the IEEE/CVF Conference on Computer Vision and Pattern Recognition},
  pages={1178--1187},
  year={2023}
}

@article{efficient-tta,
  title={Efficient test-time adaptation for super-resolution with second-order degradation and reconstruction},
  author={Deng, Zeshuai and Chen, Zhuokun and Niu, Shuaicheng and Li, Thomas and Zhuang, Bohan and Tan, Mingkui},
  journal={Advances in Neural Information Processing Systems},
  volume={36},
  pages={74671--74701},
  year={2023}
}

@inproceedings{fbi,
  title={Fbi-denoiser: Fast blind image denoiser for poisson-gaussian noise},
  author={Byun, Jaeseok and Cha, Sungmin and Moon, Taesup},
  booktitle={Proceedings of the IEEE/CVF Conference on Computer Vision and Pattern Recognition},
  pages={5768--5777},
  year={2021}
}

@article{noise2noise,
  title={Noise2Noise: Learning image restoration without clean data},
  author={Lehtinen, Jaakko and Munkberg, Jacob and Hasselgren, Jon and Laine, Samuli and Karras, Tero and Aittala, Miika and Aila, Timo},
  journal={arXiv preprint arXiv:1803.04189},
  year={2018}
}

@article{bic,
  title={Estimating the dimension of a model},
  author={Schwarz, Gideon},
  journal={The annals of statistics},
  pages={461--464},
  year={1978},
  publisher={JSTOR}
}

@article{bma,
  title={Bayesian model averaging: a tutorial (with comments by M. Clyde, David Draper and EI George, and a rejoinder by the authors},
  author={Hoeting, Jennifer A and Madigan, David and Raftery, Adrian E and Volinsky, Chris T},
  journal={Statistical science},
  volume={14},
  number={4},
  pages={382--417},
  year={1999},
  publisher={Institute of Mathematical Statistics}
}

@article{drunet,
  title={Plug-and-play image restoration with deep denoiser prior},
  author={Zhang, Kai and Li, Yawei and Zuo, Wangmeng and Zhang, Lei and Van Gool, Luc and Timofte, Radu},
  journal={IEEE Transactions on Pattern Analysis and Machine Intelligence},
  volume={44},
  number={10},
  pages={6360--6376},
  year={2021},
  publisher={IEEE}
}

@article{ffdnet,
  title={FFDNet: Toward a fast and flexible solution for CNN-based image denoising},
  author={Zhang, Kai and Zuo, Wangmeng and Zhang, Lei},
  journal={IEEE Transactions on Image Processing},
  volume={27},
  number={9},
  pages={4608--4622},
  year={2018},
  publisher={IEEE}
}

@inproceedings{neighbor2neighbor,
  title={Neighbor2neighbor: Self-supervised denoising from single noisy images},
  author={Huang, Tao and Li, Songjiang and Jia, Xu and Lu, Huchuan and Liu, Jianzhuang},
  booktitle={Proceedings of the IEEE/CVF conference on computer vision and pattern recognition},
  pages={14781--14790},
  year={2021}
}

@article{rpg,
  title={RPG-VST: Robust Poisson-Gaussian Variance Stabilization for Blind RAW Denoising},
  author={Wang, Wenbin and Luo, Xiaotong and Gao, Yuan and Zeng, Wenjun},
  journal={IEEE Signal Processing Letters},
  year={2026},
  publisher={IEEE}
}

@article{yond,
  title={Yond: Practical blind raw image denoising free from camera-specific data dependency},
  author={Feng, Hansen and Wang, Lizhi and Huang, Yiqi and Li, Tong and Zhu, Lin and Huang, Hua},
  journal={IEEE Transactions on Pattern Analysis and Machine Intelligence},
  year={2026},
  publisher={IEEE}
}

@article{mamba,
  title={Retinex-rawmamba: Bridging demosaicing and denoising for low-light raw image enhancement},
  author={Chen, Xianmin and Han, Longfei and Huang, Peiliang and Feng, Xiaoxu and Zhang, Dingwen and Han, Junwei},
  journal={IEEE Transactions on Circuits and Systems for Video Technology},
  volume={36},
  number={1},
  pages={406--420},
  year={2025},
  publisher={IEEE}
}

@inproceedings{noise2noiseflow,
  title={Noise2noiseflow: Realistic camera noise modeling without clean images},
  author={Maleky, Ali and Kousha, Shayan and Brown, Michael S and Brubaker, Marcus A},
  booktitle={2022 IEEE/CVF Conference on Computer Vision and Pattern Recognition (CVPR)},
  pages={17611--17620},
  year={2022},
  organization={IEEE}
}

@inproceedings{estimating,
  title={Estimating fine-grained noise model via contrastive learning},
  author={Zou, Yunhao and Fu, Ying},
  booktitle={2022 IEEE/CVF Conference on Computer Vision and Pattern Recognition (CVPR)},
  pages={12672--12681},
  year={2022},
  organization={IEEE}
}

@inproceedings{n2v,
  title={Noise2void-learning denoising from single noisy images},
  author={Krull, Alexander and Buchholz, Tim-Oliver and Jug, Florian},
  booktitle={2019 IEEE/CVF conference on computer vision and pattern recognition (CVPR)},
  pages={2124--2132},
  year={2019},
  organization={IEEE}
}


\end{document}


\maketitle

\section{Additional Visual Comparisons on SIDD}
To further demonstrate the effectiveness of VISTA, we provide additional qualitative comparisons on the SIDD Medium dataset. Since raw noise characteristics vary across different camera sensors, we select representative scenes from all five cameras, including GP, S6, IP, G4, and N6, for visual evaluation.

We compare VISTA with eight representative raw image denoising methods, including BM3D, NAFNet, DCDNet, PAP+HB, Neighbor2Neighbor, Noise2VST, and VISTA-Lite. Note that PAP+HB is only available for three cameras (S6, GP, and IP) following its original evaluation protocol. For each camera, we provide the noisy input, denoising results from all applicable methods, and the corresponding ground truth image.

\begin{figure*}[h]
\centering
\includegraphics[width=0.75\linewidth]{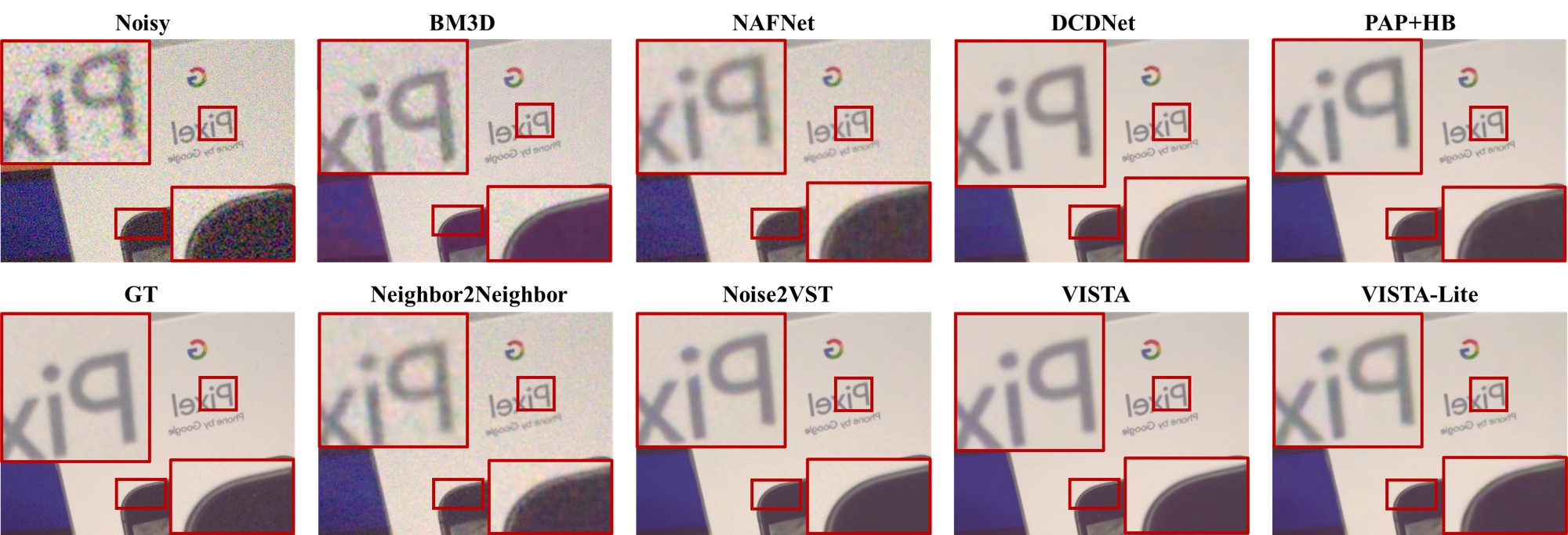}

\vspace{2mm}

\includegraphics[width=0.75\linewidth]{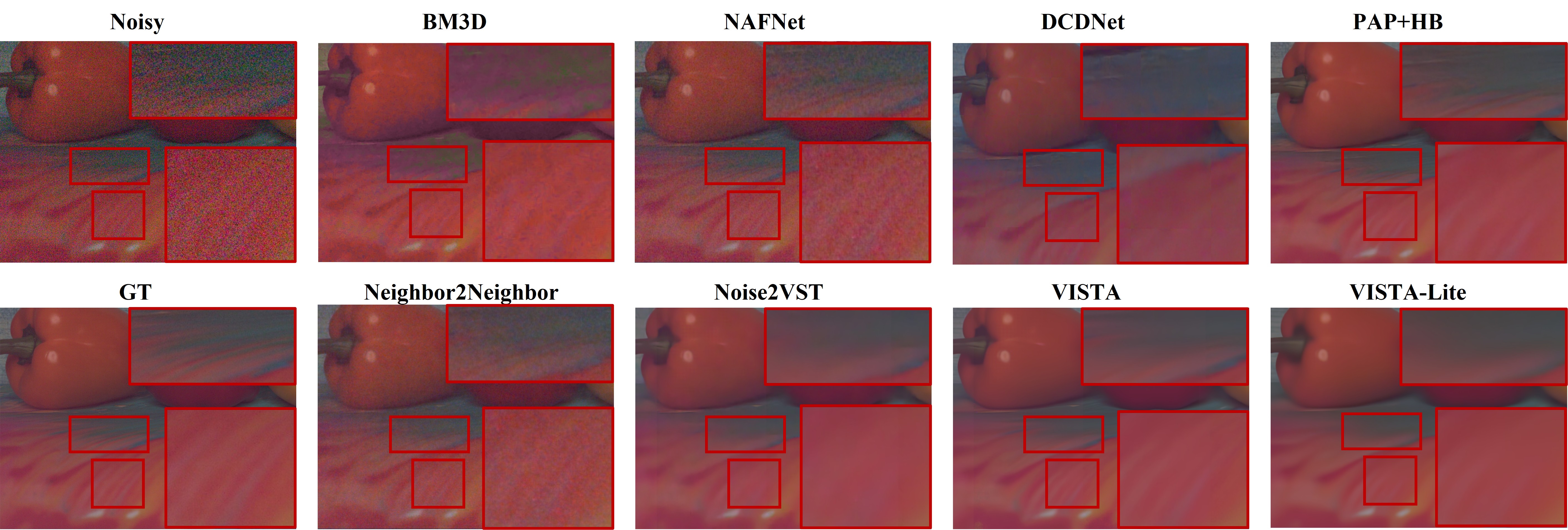}

\vspace{2mm}

\includegraphics[width=0.75\linewidth]{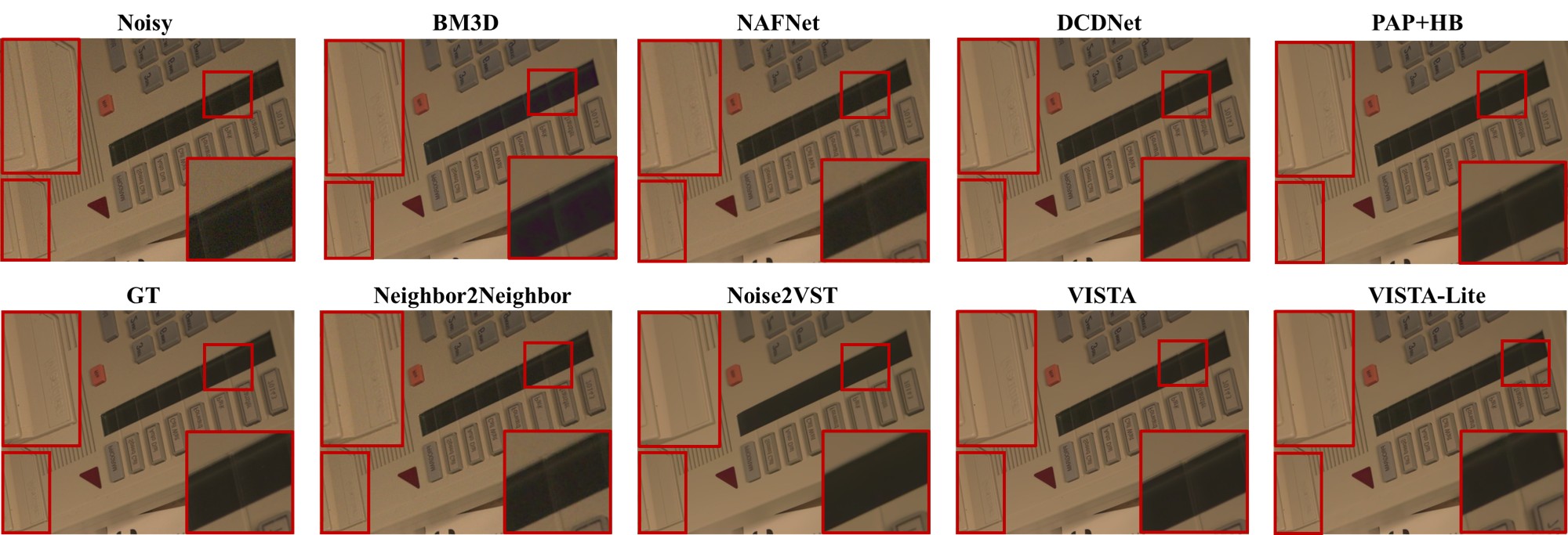}

\vspace{2mm}

\includegraphics[width=0.75\linewidth]{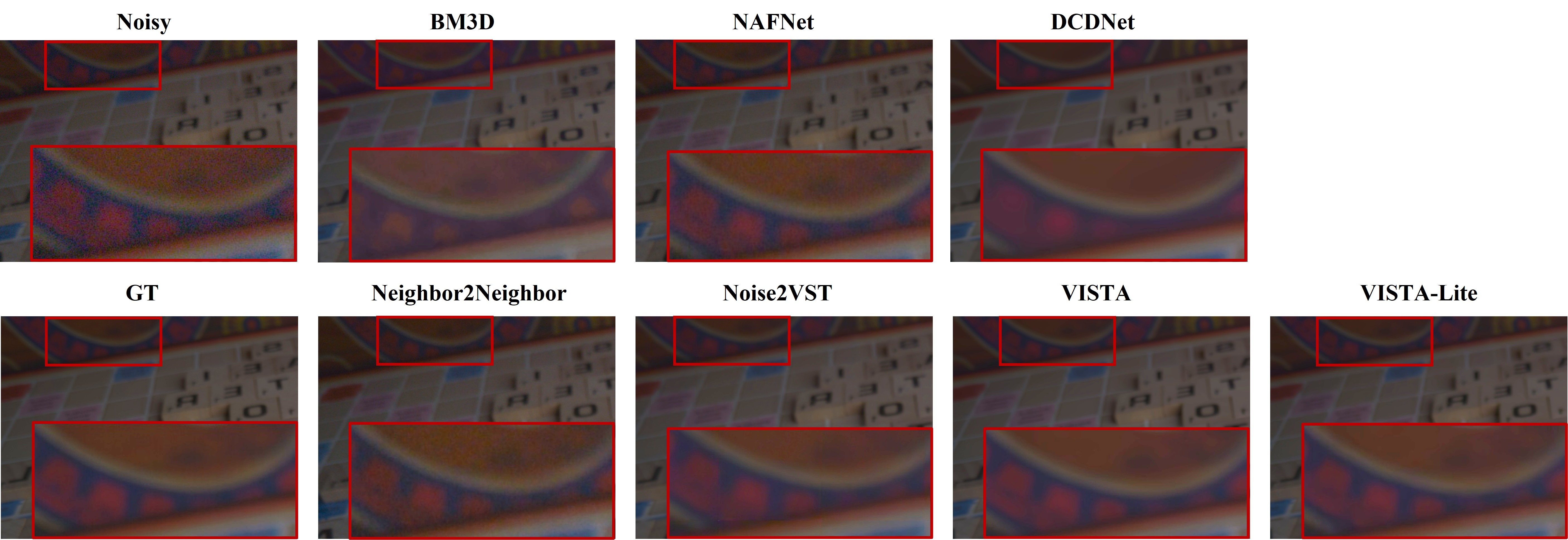}

\vspace{2mm}

\includegraphics[width=0.75\linewidth]{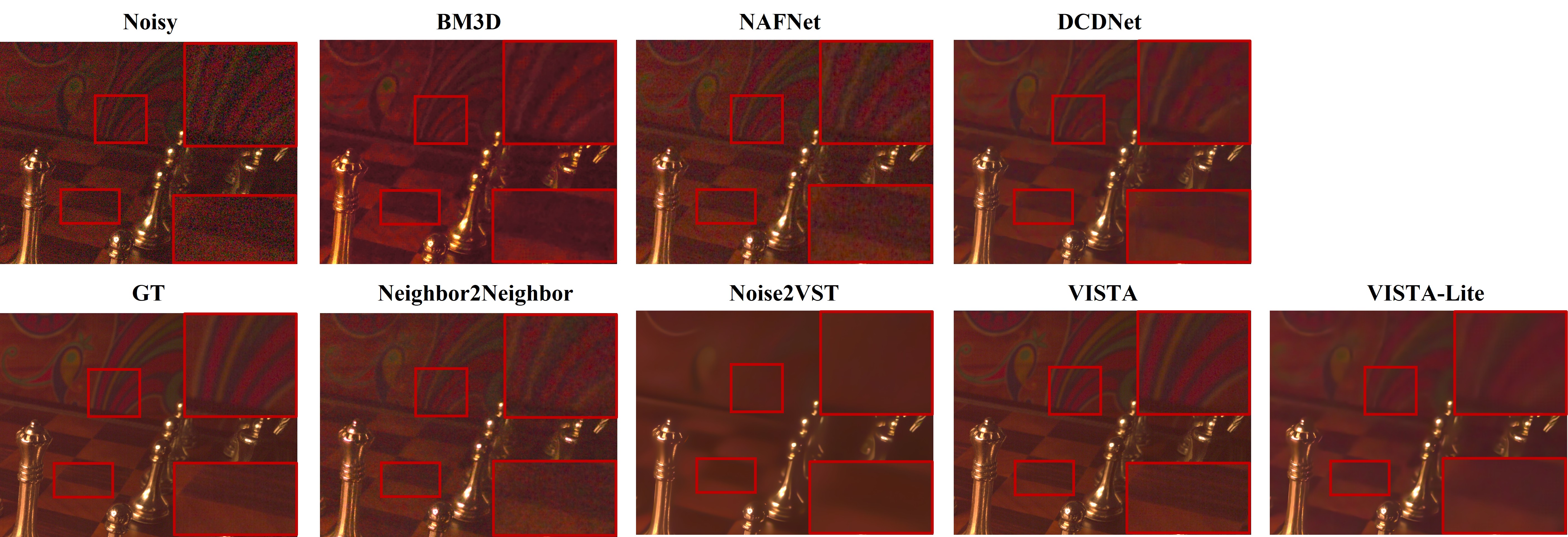}

\caption{
Qualitative comparison on the SIDD dataset.
Results are shown for five cameras: GP, S6, IP, G4, and N6.
}
\label{fig:visual_sidd}
\end{figure*}

As shown in Fig.~\ref{fig:visual_sidd}, VISTA consistently achieves competitive visual quality across different camera sensors. Compared with existing methods, VISTA effectively removes sensor noise while preserving fine textures and structural details. In challenging regions with weak illumination and complex patterns, existing methods may suffer from residual noise or over-smoothing artifacts, whereas VISTA produces cleaner and more faithful reconstructions.

Furthermore, VISTA-Lite maintains comparable visual quality while using a lightweight backbone, demonstrating the effectiveness of the proposed test-time adaptation strategy under different computational requirements.

\section{Additional No-Reference Image Quality Comparisons on SIDD}

To further evaluate the perceptual quality of the denoised images, we incorporate three no-reference image quality assessment (NR-IQA) metrics, namely MUSIQ, MANIQA, and CLIPIQA. The results are reported in Table~\ref{tab:nriqa}.

As shown in Table~\ref{tab:nriqa}, VISTA achieves consistently competitive performance across the five camera sensors.

\begin{table*}[htbp]
\centering
\small
\setlength{\tabcolsep}{2pt}
\renewcommand{\arraystretch}{1.5} 
\begin{tabular}{c l *{5}{ccc}}
\toprule
\multirow{2}{*}{\textbf{Category}} & \multirow{2}{*}{\textbf{Method}} & \multicolumn{2}{c}{\textbf{GP (n=44)}} & \multicolumn{2}{c}{\textbf{S6 (n=28)}} & \multicolumn{2}{c}{\textbf{IP (n=74)}} & \multicolumn{2}{c}{\textbf{G4 (n=20)}} & \multicolumn{2}{c}{\textbf{N6 (n=28)}} \\
\cmidrule(lr){3-4} \cmidrule(lr){5-6} \cmidrule(lr){7-8} \cmidrule(lr){9-10} \cmidrule(lr){11-12}
& & MUSIQ & MANIQA & MUSIQ & MANIQA & MUSIQ & MANIQA & MUSIQ & MANIQA & MUSIQ & MANIQA \\
\midrule

Traditional & \begin{tabular}[c]{@{}l@{}}BM3D\end{tabular}
& 56.815  & 0.487 
& 49.247  & 0.490 
& 51.298  & 0.423 
& 43.230  & 0.406 
& 39.562  & 0.475 \\
\cmidrule(lr){1-12}

\multirow{3}{*}{\shortstack[c]{Learning-\\[-2pt]Based}} 

& \begin{tabular}[c]{@{}l@{}}NAFNet\end{tabular} 
& 60.403  & 0.479 
& 50.846  & 0.571 
& 51.412  & 0.511
& 50.214  & 0.498 
& 45.843  & \underline{0.557} \\

& \begin{tabular}[c]{@{}l@{}}Retinex-RAWMamba\end{tabular}
& 63.568  & 0.491 
& 52.051  & 0.542 
& 57.195  & 0.489
& 47.745  & 0.417 
& 44.963  & 0.496 \\

& \begin{tabular}[c]{@{}l@{}}YOND\end{tabular}
& 62.262  & 0.504 
& 53.297  & 0.544 
& \underline{58.560}  & 0.486
& 48.070  & 0.478 
& 43.328  & 0.503 \\

\cmidrule(lr){1-12}
\multirow{1}{*}{\shortstack[c]{Synthetic\\[-2pt]Data}} 
& \begin{tabular}[c]{@{}l@{}}PAP+HB\end{tabular}
& \underline{64.479}  & 0.548 
& 53.946  & 0.570 
& 56.641  & 0.492 
& --  & -- 
& --  & -- \\
\cmidrule(lr){1-12}

\multirow{1}{*}{\shortstack[c]{Self-\\[-2pt]Supervised}} 
& \begin{tabular}[c]{@{}l@{}}DCDNet\end{tabular}
& 59.364 & 0.515
& \textbf{59.213}  & 0.534
& 50.327  & 0.506
& 45.921  & 0.485
& 44.351  & 0.532 \\
\cmidrule(lr){1-12}

\multirow{3}{*}{TTA} 
& \begin{tabular}[c]{@{}l@{}}Neighbor2Neighbor\end{tabular}
& 63.541  & \underline{0.560}
& 54.025  & 0.568
& 55.723  & 0.534 
& \underline{52.430}  & 0.493 
& 42.509  & 0.481 \\

& \begin{tabular}[c]{@{}l@{}}Noise2VST\end{tabular}
& 61.648  & 0.604 
& 54.776  & \textbf{0.592} 
& 52.597  & \underline{0.550} 
& 46.718  & \underline{0.506} 
& \textbf{46.476}  & 0.556 \\

& \cellcolor{gray!10}\begin{tabular}[c]{@{}l@{}}VISTA (Ours)\end{tabular}
& \cellcolor{gray!10}\textbf{67.559}  & \cellcolor{gray!10}\textbf{0.569}
& \cellcolor{gray!10}\underline{58.075}  & \cellcolor{gray!10}\underline{0.583}
& \cellcolor{gray!10}\textbf{60.536}  & \cellcolor{gray!10}\textbf{0.614}
& \cellcolor{gray!10}\textbf{54.211}  & \cellcolor{gray!10}\textbf{0.517}
& \cellcolor{gray!10}\underline{46.367}  & \cellcolor{gray!10}\textbf{0.615} \\

\bottomrule
\end{tabular}
\caption{No-Reference image quality results on the SIDD dataset. All metrics are evaluated in the sRGB domain after ISP. The best and second-best results are highlighted in \textbf{bold} and \underline{underline}, respectively.}
\label{tab:nriqa}
\end{table*}

\section{Implementation Details}

The implementation details and hyperparameter settings of VISTA are summarized in Table~\ref{tab:setting}.

\begin{table}[!t]
    \centering
    \renewcommand{\arraystretch}{1.15}
    \setlength{\tabcolsep}{6pt}
    \begin{tabular}{c l c}
        \toprule
        Category & Hyperparameter & Value \\
        \midrule

        \multirow{3}{*}{Loss}
        & $\mathcal{L}_{\mathrm{VST}}$ & 1.0 \\
        & $\mathcal{L}_{\mathrm{pixel}}$ & 0.1 \\
        & $\mathcal{L}_{\mathrm{reg}}$ & 0.05 \\
        \midrule

        \multirow{5}{*}{\shortstack[c]{TTA\\[-2pt]Optimization}}
        & Optimizer & AdamW \\
        & Initial learning rate & 0.01 \\
        & Alternating optimization cycles & 10 \\
        & Adaptation batch size & 4 \\
        & Adaptation crop size & $512\times512$ \\
        \midrule

        \multirow{1}{*}{\shortstack[c]{Blind-spot\\[-2pt]Masking}}
        & Mask ratio & 5\% \\[4pt]
        \midrule

        \multirow{2}{*}{Denoiser}
        & VISTA backbone & DRUNet \\
        & VISTA-Lite backbone & FFDNet \\
        \midrule

        \multirow{2}{*}{Inference}
        & Patch size & $512\times512$ \\
        & Shift padding & 32 pixels \\

        \bottomrule
    
    \end{tabular}
    \caption{Implementation details and hyperparameter settings of VISTA.}
    \label{tab:setting}
\end{table}

\section{Camera-wise Distribution of Parameters}
To further investigate the behavior of VISTA across different camera sensors, we analyze the distributions of the optimized parameters, including the noise-level scaling factors $\theta_\alpha$ and $\theta_{\sigma^2}$. For each camera, we collect the corresponding parameter estimates across all test images and report their mean and standard deviation.

As shown in Table \ref{tab:distribution}, $\theta_\alpha$ exhibits relatively low variation, indicating consistent adaptation of the signal-dependent noise parameter across images. In comparison, $\theta_{\sigma^2}$ shows larger variability, suggesting that the adaptation of the signal-independent noise component is more dependent on image-specific noise characteristics. These results demonstrate that VISTA adjusts its parameters according to the noise characteristics of individual images rather than relying on fixed camera-specific configurations.


\begin{table}[t]
    \centering
    \renewcommand{\arraystretch}{1.2}
    \setlength{\tabcolsep}{8pt}
    \begin{tabular}{lcccc}
        \toprule
        \multirow{2}{*}{Camera} &
        \multicolumn{2}{c}{$\theta_\alpha$} &
        \multicolumn{2}{c}{$\theta_{\sigma^2}$} \\
        \cmidrule(lr){2-3}
        \cmidrule(lr){4-5}
        & Mean & Std & Mean & Std \\
        \midrule
        GP & 0.0784 & 0.0023 & 0.0570 & 0.0353 \\
        IP & 0.0737 & 0.0129 & 0.0700 & 0.0246 \\
        S6 & 0.1246 & 0.0072 & 0.1066 & 0.0444 \\
        G4 & 0.1259 & 0.0032 & 0.1006 & 0.0517 \\
        N6 & 0.1274 & 0.0015 & 0.1090 & 0.0453 \\
        \bottomrule
    \end{tabular}
    \caption{Camera-wise statistics of optimized parameters}
    \label{tab:distribution}
\end{table}

\section{Effect of Noise Parameter Estimation}

To further validate the effectiveness of our noise parameter estimation scheme, we provide detailed PG model fitting analysis using real noisy-clean raw pairs from the SIDD dataset.

Following the same experimental settings as the SIDD experiments, we compare PG parameters obtained from three different sources: (1) the camera-specific noise parameters provided by SIDD, (2) the noise parameters estimated by PAP+HB, and (3) our proposed image-specific noise parameter estimation method VISTA. Since PAP+HB only provides noise parameters for three cameras, its results are only reported for the corresponding samples.

For each paired noisy-clean raw image, we divide the image into non-overlapping $32\times32$ tiles and extract empirical noise statistics for each tile and channel. Specifically, for the $t$-th tile, the observed signal intensity and noise variance are estimated as:

\begin{equation}
\left\{
\begin{aligned}
\hat{\mu}_t &=
\frac{1}{2}
\left(
\overline{\mathbf{y}}_t+
\overline{\mathbf{x}}_t
\right),\\
\hat{v}_t &=
\mathrm{Var}
\left(
\mathbf{y}_t-\mathbf{x}_t
\right),
\end{aligned}
\right.
\end{equation}
where $\mathbf{y}_t$ and $\mathbf{x}_t$ denote the noisy and clean RAW patches, respectively, and $\overline{\mathbf{y}}_t$ and $\overline{\mathbf{x}}_t$ represent their mean intensities. The resulting pairs $(\hat{\mu}_t,\hat{v}_t)$ constitute the observed statistics, characterizing the empirical signal-dependent noise distribution across different spatial regions and channels. We then fit the PG noise model to these statistics using different parameter estimation strategies, allowing us to directly evaluate how accurately each method captures the underlying noise characteristics of real raw images.

\subsection{Visualization of Noise Model Fitting}

To provide an intuitive comparison, we select several representative noisy-clean raw pairs from the SIDD dataset for visualization.

\begin{figure*}[h]
\centering
\includegraphics[width=\linewidth]{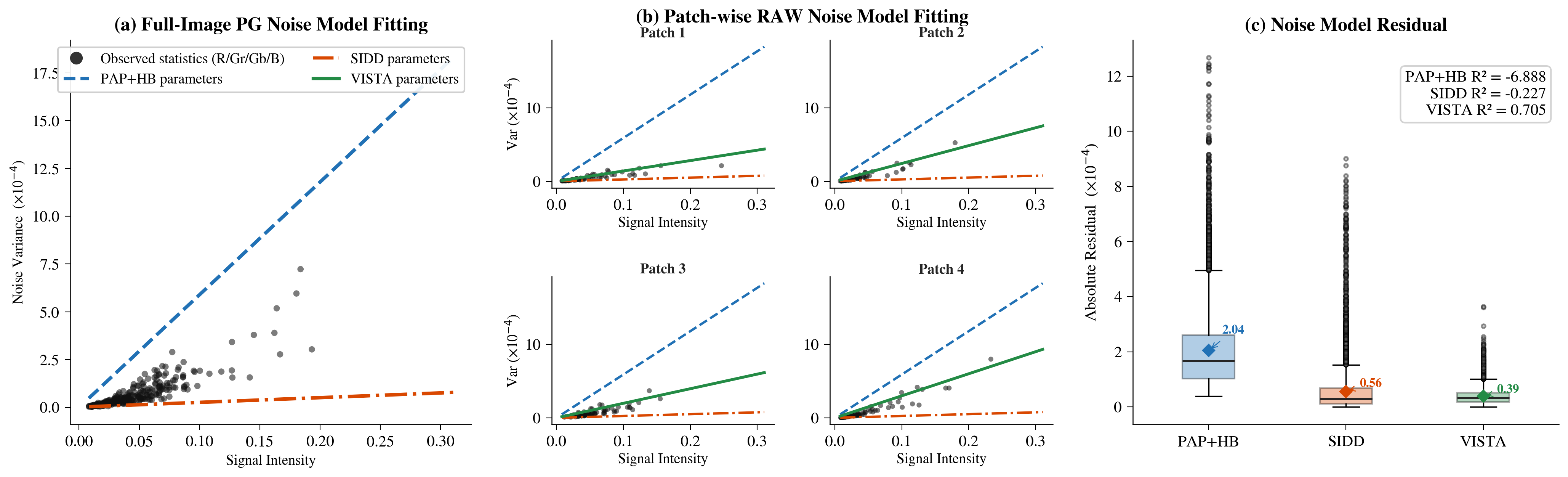}
\caption{
Visualization of Poisson-Gaussian noise model fitting on a representative raw image from the SIDD Medium dataset.
(a) Full-image noise statistics with fitted PG models using SIDD, PAP+HB, and our estimated parameters.
(b) Patch-wise fitting results on four spatial regions.
(c) Absolute residual distributions and corresponding $R^2$ values.
The proposed estimation method achieves more accurate noise modeling with smaller fitting errors.
}
\label{fig:fit_gp}
\end{figure*}

\begin{figure*}[h]
\centering
\includegraphics[width=\linewidth]{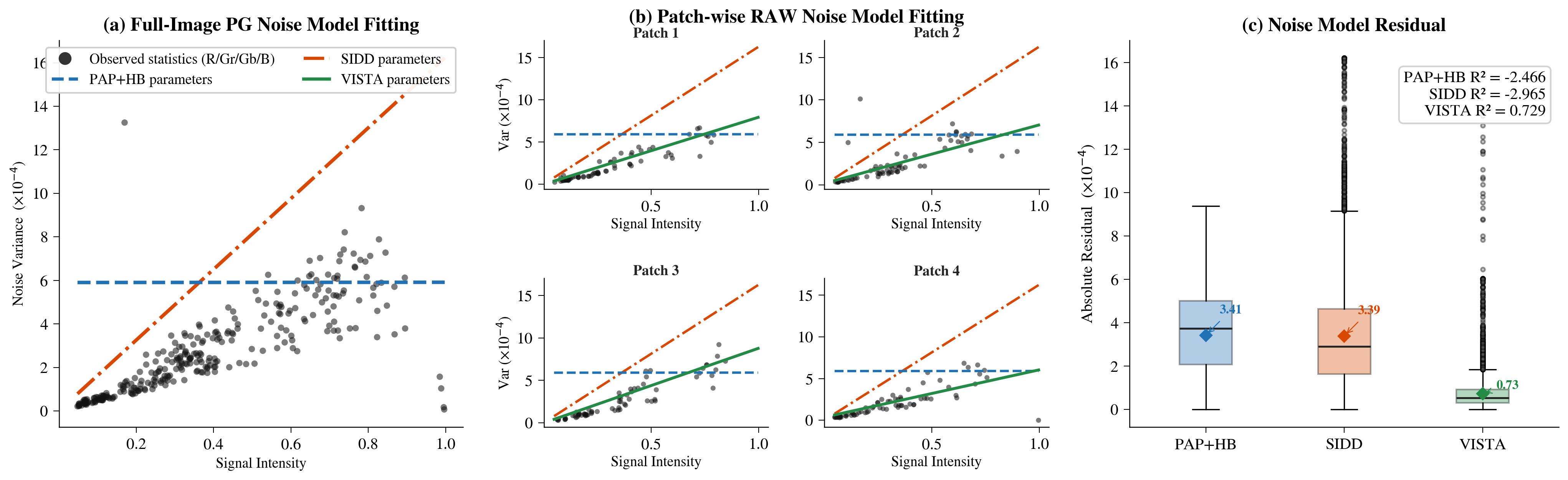}
\caption{
Visualization of Poisson-Gaussian noise model fitting on a representative SIDD Medium raw image (S6 camera).
(a) Full-image PG model fitting.
(b) Patch-wise fitting on four local regions.
(c) Residual distributions and fitting accuracy comparison.
}
\label{fig:fit_s6}
\end{figure*}

\begin{figure*}[h]
\centering
\includegraphics[width=\linewidth]{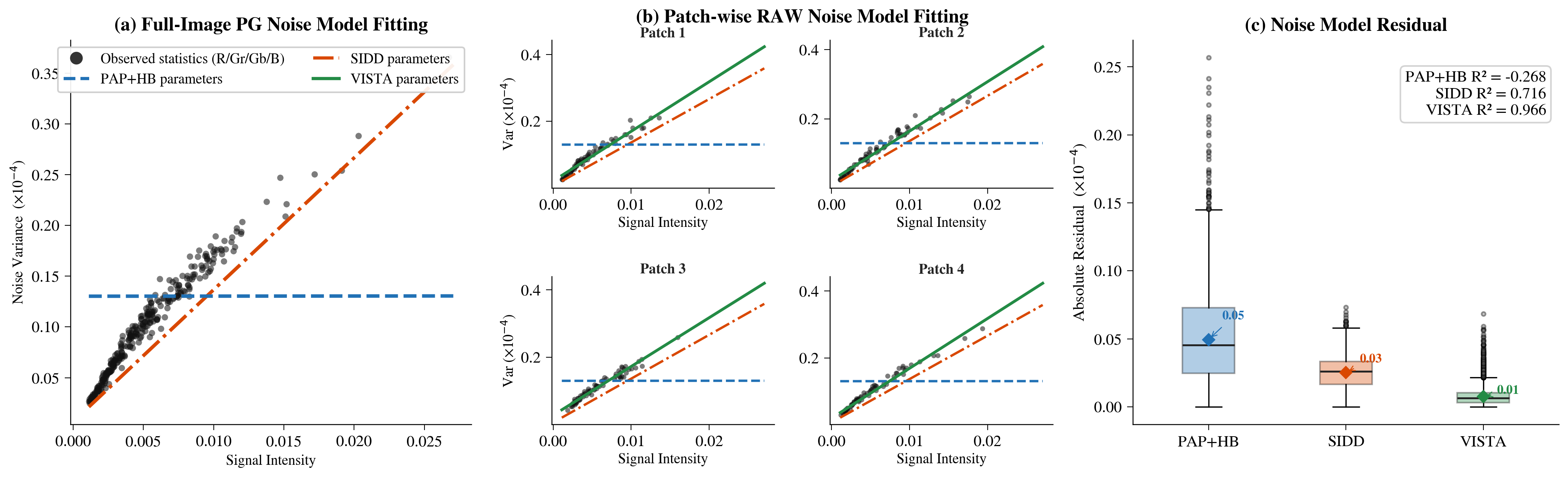}
\caption{
Visualization of Poisson-Gaussian noise model fitting on a representative SIDD Medium raw image (IP camera).
(a) Full-image PG model fitting.
(b) Patch-wise fitting on four local regions.
(c) Residual distributions and fitting accuracy comparison.
}
\label{fig:fit_ip}
\end{figure*}

As shown in Fig.~\ref{fig:fit_gp}--\ref{fig:fit_ip}, each visualization consists of three parts. 
The full-image fitting results in (a) compare the empirical noise statistics with PG models estimated by different strategies. 
The patch-wise analysis in (b) further divides the image into four regions to investigate the spatial variation of noise characteristics. 
The residual comparison in (c) quantitatively measures the fitting errors using absolute residual distributions and the corresponding $R^2$ values.

The results show that the SIDD-provided parameters and PAP+HB parameters can capture the general signal-dependent noise trend, but they cannot accurately fit the noise distribution of individual images. This limitation is mainly caused by the use of fixed camera-level noise profiles, which ignore image-specific noise variations.

In contrast, our estimated parameters achieve closer fitting curves across both global and local regions, producing lower residual errors and higher $R^2$ values. These results demonstrate that the proposed estimation strategy provides more accurate image-specific PG noise modeling.

\begin{figure*}[t]
\centering
\begin{minipage}{\linewidth}
    \centering
    \includegraphics[width=\linewidth]{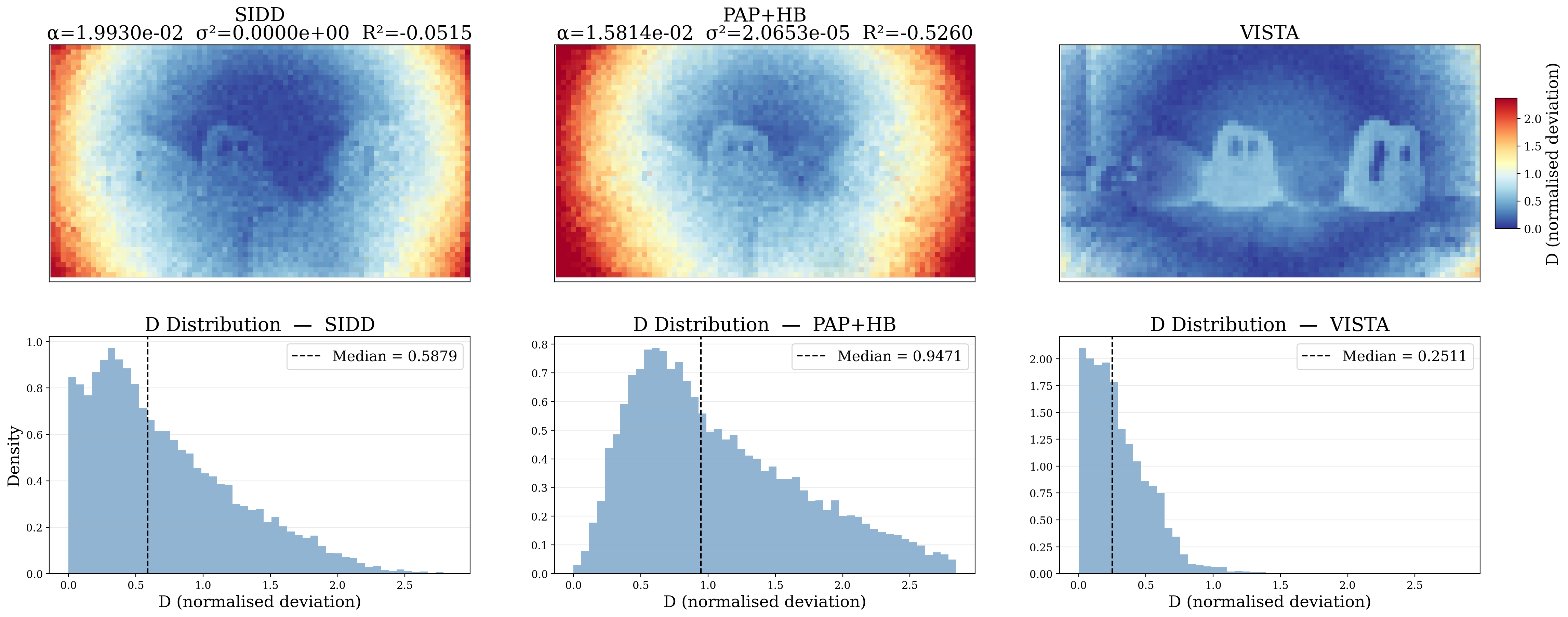}
    \centerline{(a)}
\end{minipage}

\vspace{0.3em}

\begin{minipage}{\linewidth}
    \centering
    \includegraphics[width=\linewidth]{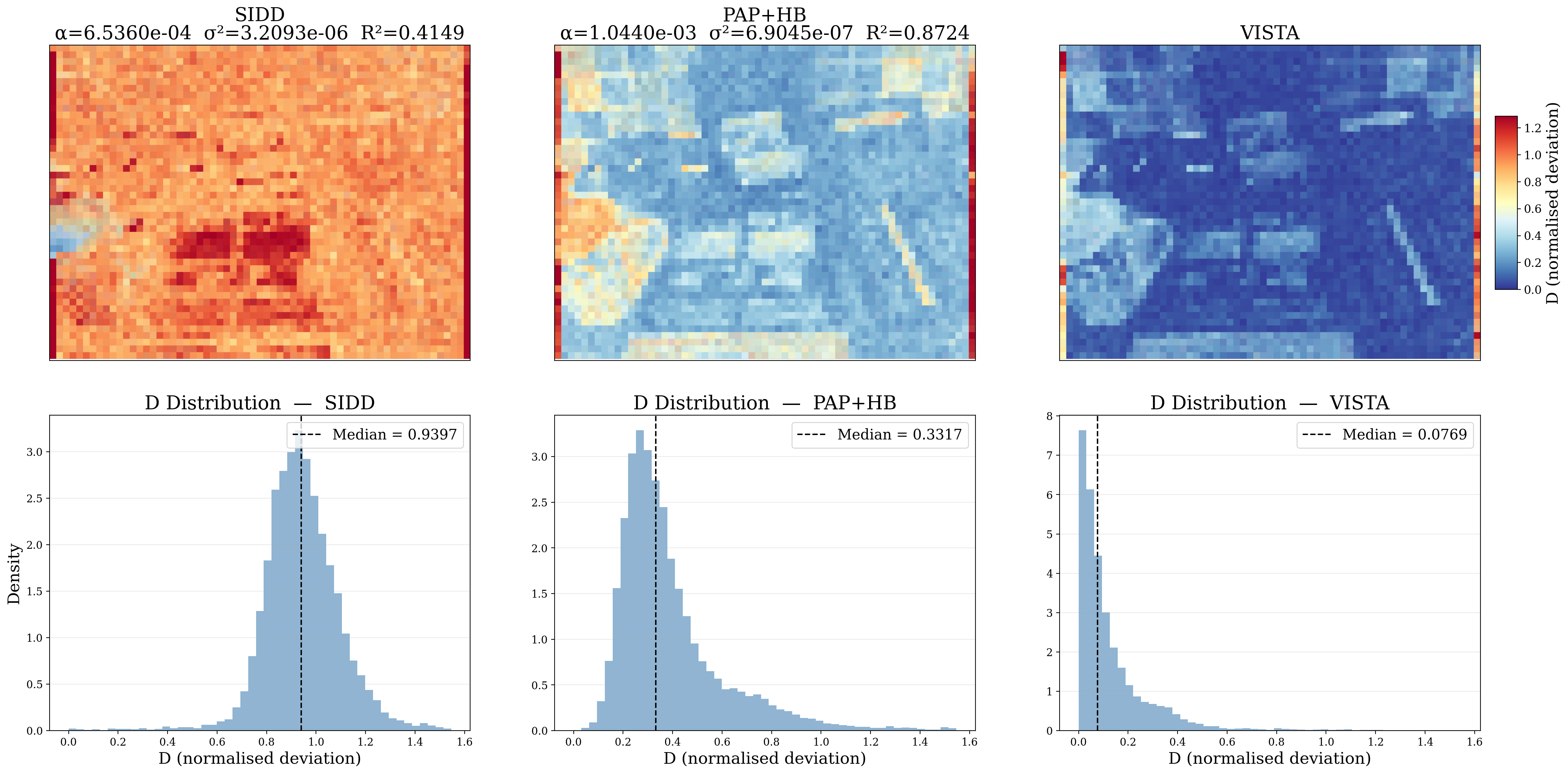}
    \centerline{(b)}
\end{minipage}

\caption{
Visualization of spatial Poisson-Gaussian noise model deviation on two representative SIDD Medium raw images.
(a) and (b) correspond to different camera sensors in the SIDD Medium dataset. For each subfigure, the first row presents the spatial deviation maps under a shared color scale, while the second row shows the corresponding deviation distributions. The PG parameters $(\alpha,\sigma^2)$ and fitting accuracy $R^2$ are reported above each map.
}
\label{fig:deviation}
\end{figure*}

\FloatBarrier

\subsection{Visualization of Noise Model Deviation}

To further analyze the accuracy of different noise parameter estimation strategies, we visualize the spatial deviation between the empirical noise variance and the fitted PG noise model on representative raw images. 
Different from the global fitting accuracy measured by $R^2$, the deviation map provides a pixel-level evaluation of noise model mismatch and reveals whether the estimated parameters can accurately describe the spatially varying noise characteristics within an individual image. 

For each local tile, the normalized deviation is computed as:
\begin{equation}
D_t=
\frac{
|\hat{v}_t-v_t|
}
{v_t+\epsilon},
\end{equation}
where $\hat{v}_t$ denotes the empirical noise variance estimated from the raw image, and $v_t=\alpha\hat{\mu}_t+\sigma^2$ represents the variance predicted by the fitted PG model. Here, $\alpha$ and $\sigma^2$ are the estimated PG parameters, corresponding to the signal-dependent and signal-independent noise components, respectively. The normalization term $(v_t+\epsilon)$ is introduced to avoid instability in low-variance regions and enables comparison across different signal intensities. 

A smaller deviation indicates that the estimated noise parameters better characterize the actual sensor noise distribution and provide a more accurate approximation of the underlying noise generation process.

As shown in Fig.~\ref{fig:deviation}, we select two representative raw images from the SIDD Medium dataset for visualization. Each subfigure compares three noise parameter sources, including the SIDD-provided parameters, PAP+HB estimated parameters, and our proposed VISTA parameters. 

Across different images, SIDD and PAP+HB exhibit larger deviation regions and wider error distributions, indicating that fixed camera-level noise profiles cannot fully capture image-specific noise variations. This mismatch is mainly caused by the fact that the actual noise statistics of a raw image are affected by multiple factors, including exposure conditions, scene intensity distribution, and sensor response variations, which cannot be fully described by a single camera-level noise model. In contrast, VISTA achieves lower and more concentrated deviation distributions, demonstrating better agreement between the estimated PG model and the real sensor noise characteristics. By adapting the noise parameters to each individual raw image, VISTA reduces the model mismatch in both low- and high-intensity regions, providing a more accurate noise representation for subsequent variance stabilization and denoising.

\subsection{Quantitative Evaluation of Noise Model Fitting}

To further avoid bias from individual examples, we evaluate the fitting accuracy over all available SIDD noisy-clean raw pairs. Table~\ref{tab:R2} summarizes the average $R^2$ values of the fitted PG models using different noise parameter sources.

The proposed VISTA estimation achieves the highest average $R^2$ across 3 cameras, outperforming the SIDD-provided parameters and PAP+HB. This indicates that the image-specific noise parameters estimated by VISTA provide a more accurate characterization of the real sensor noise distribution.
\begin{table}[H]
    \centering
      \begin{tabular}{l c c c c}
        \toprule
        Camera & \#Imgs & SIDD & PAP+HB & VISTA \\
        \midrule
        GP & 44 & 0.748 & 0.745 & \cellcolor{gray!10}0.753 \\
        IP & 74 & 0.451 & 0.597 & \cellcolor{gray!10}0.673 \\
        S6 & 28 & 0.152 & -0.922 & \cellcolor{gray!10}0.678 \\
        \bottomrule
      \end{tabular}
    \caption{Quantitative comparison of PG noise model fitting accuracy on SIDD Dataset. The $R^2$ values are averaged over all available noisy-clean raw pairs for each camera.}
    \label{tab:R2}
\end{table}